\documentclass{article} 
\usepackage{iclr2027_conference,times}

\usepackage{amsmath,amsfonts,bm}

\def\eqref#1{equation~\ref{#1}}

\def\1{\bm{1}}

\def\vtheta{{\bm{\theta}}}

\def\vh{{\bm{h}}}

\def\vp{{\bm{p}}}

\def\vx{{\bm{x}}}

\def\vz{{\bm{z}}}

\DeclareMathAlphabet{\mathsfit}{\encodingdefault}{\sfdefault}{m}{sl}
\SetMathAlphabet{\mathsfit}{bold}{\encodingdefault}{\sfdefault}{bx}{n}

\def\sC{{\mathbb{C}}}

\def\sI{{\mathbb{I}}}

\def\sP{{\mathbb{P}}}

\newcommand{\R}{\mathbb{R}}

\newcommand{\KL}{D_{\mathrm{KL}}}

\usepackage{hyperref}
\usepackage{url}
\usepackage{booktabs}
\usepackage{multirow}
\usepackage{graphicx}
\usepackage{caption}
\usepackage{longtable}
\usepackage{xcolor}
\usepackage[table]{xcolor}

\title{PointCRO: Class-Competition Relative Optimization for Point Cloud Segmentation}

\author{Xinxing Yu\textsuperscript{1}, Tianshun Han\textsuperscript{2,}\thanks{Corresponding authors.}, Yuzhong Wang\textsuperscript{1}, Yunqing Jiang\textsuperscript{1}, Zhuotao Xu\textsuperscript{1}, Liying Yang\textsuperscript{1}, \\
\textbf{Hao Mo\textsuperscript{1}, Caichun Cen\textsuperscript{1,3}, Yong Ren\textsuperscript{4} \& Yanyan Liang\textsuperscript{1,}\footnotemark[1]} \\[4pt]
\small \textsuperscript{1}\,Faculty of Computer and Data Science, Macau University of Science and Technology, Macau, China \\
\small \textsuperscript{2}\,Department of Automation, Tsinghua University, Beijing, China \\
\small \textsuperscript{3}\,Guangxi Key Laboratory of Machine Vision and Intelligent Control, Wuzhou University, Wuzhou, China \\
\small \textsuperscript{4}\,Applied Technology College, Soochow University, Suzhou, China \\[6pt]
\small \texttt{astrumyu@gmail.com} \quad \texttt{hants@mail.tsinghua.edu.cn} \quad \texttt{yyliang@must.edu.mo}
}
\iclrfinalcopy

\begin{document}
\maketitle

\begin{abstract}
Current regularization methods for point cloud segmentation typically rely on surrogate objectives defined over feature geometry or output distributions. Our diagnostics show that improvements in these objectives do not consistently translate into higher segmentation accuracy, motivating explicit modeling of point-wise class competition. We observe that many prediction errors arise from imbalanced competition among the ground-truth class, the most competitive incorrect class (TopWrong), and the remaining classes. To address this issue, we propose PointCRO, a prediction-state-aware fine-tuning framework that combines reward-based output regulation with representation-level regularization. Specifically, Class-Group Relative Optimization (CGRO) formulates each point prediction as a class competition and uses competition-aware relative rewards to rebalance the ground-truth, TopWrong, and remaining classes, directly correcting unfavorable prediction states rather than optimizing generic output statistics. Reward-guided Feature-level Kullback--Leibler (RFKL) regularization transfers these reward-induced preferences to pairwise feature relations, aligning representation structure with the desired competition dynamics and stabilizing the resulting prediction correction. Experiments across multiple benchmarks demonstrate consistent improvements in semantic segmentation performance. Endpoint prediction-transition analyses further show that PointCRO better balances error correction and the preservation of correct predictions, supporting prediction-state-aware class competition as a more direct optimization target and reducing the mismatch between surrogate regularization gains and segmentation improvements.
\end{abstract}

\section{Introduction}
3D understanding serves as the cornerstone for numerous applications, such as autonomous driving \citep{xin_2023_CVPR,Zhao_2025_CVPR_BFANET}, scene understanding \citep{yu_2026_aaai,yu_icml_2026,zhang_campoint_2025},reconstruction \cite{Zhu_2023_ICCV,zhu2023garnet,Yang_2023_ICCV,yu2025facnet,wang2026mcgs} and generation \cite{Yang_2025_ICCV,yang2026spatial,han2024pmmtalk,han2025pestalk}. As a fundamental task in 3D scene understanding, point cloud semantic segmentation aims to assign a semantic label to each point, providing fine-grained scene perception for downstream applications. Despite remarkable progress, accurate point-level segmentation remains challenging because many errors arise from ambiguous local competition among semantically or geometrically similar categories.
To improve segmentation performance, existing methods often introduce regularization strategies in either the feature space or the output space, such as enforcing intra-class compactness, enlarging inter-class separability and improving confidence calibration. 

However, many regularization objectives primarily optimize surrogate properties of feature geometry or output distributions rather than directly modeling point-level prediction correction. Consequently, improvements in these proxy objectives may not consistently translate into higher segmentation accuracy, suggesting a potential mismatch between surrogate regularization and task-level error correction. To examine this behavior, we conduct diagnostic analyses on ScanNet++ \citep{yeshwanth2023scannet++} and ScanNetV2 \citep{dai2017scannet} using VOLT-S~\citep{yilmaz2026volt} as a common baseline, as summarized in Table~\ref{tab:motivation_dual_dataset}. CenterLoss produces the lowest measured intra-class dispersion but decreases mIoU, whereas SupCon yields the largest feature margin with only modest segmentation gains. Similar inconsistencies are observed for output-space proxies such as ECE and TopWrong suppression. These observations motivate shifting the optimization target from generic surrogate properties toward prediction-state-aware class competition for point-level error correction.

\begin{table}[t]
\centering
\caption{
Motivating diagnostics on the relationship between generic regularization proxies and segmentation performance.
Intra-Comp., Feat. Margin, ECE, and TopWrong Supp. quantify intra-class feature compactness, G.T.--TopWrong feature separation, calibration, and dominant incorrect-class suppression, respectively; their detailed definitions are provided in Appendix~\ref{app:diagnostic_metrics}.
Improvements in individual proxy metrics are not consistently accompanied by higher mIoU.
}
\label{tab:motivation_dual_dataset}
\setlength{\tabcolsep}{2pt}
\resizebox{\linewidth}{!}{
\begin{tabular}{llccccc}
\toprule
\multirow{2}{*}{Dataset} & \multirow{2}{*}{Method} 
& \multicolumn{2}{c}{Feature-Space Proxies} 
& \multicolumn{2}{c}{Output-Space Proxies} 
& Task Perf. \\
\cmidrule(lr){3-4} \cmidrule(lr){5-6} \cmidrule(lr){7-7}
& & Intra-Comp. $\downarrow$ & Feat. Margin $\uparrow$ 
& ECE $\downarrow$ &  TopWrong Supp. $\uparrow$ 
& mIoU (\%) $\uparrow$ \\
\midrule
\multirow{6}{*}{ScanNet++}
& VOLT-S Baseline & 0.178 & 0.393 & 0.049 & 0.0000 & 50.2 \\
\cmidrule(l){2-7}
& + CenterLoss     & \textbf{0.082} & 0.120 & 0.038 & 0.0027 & 49.5  \\
& + SupCon         & 0.258 & \textbf{0.663} & 0.041 & 0.0031 & 50.6  \\
& +  CE-Margin      & 0.175 & 0.368 & 0.036 & -0.0045 & 50.2  \\
& + Conf. Penalty  & 0.142 & 0.317 & 0.378 & \textbf{0.0411} & 50.2  \\
\cmidrule(l){2-7}
& + PointCRO (Ours) & 0.180 & 0.411 & \textbf{0.031} & 0.0005 & \textbf{51.2}  \\
\midrule
\multirow{6}{*}{ScanNetV2}
& VOLT-S Baseline & 0.185 & 0.398 & 0.028 & 0.0000 & 77.3 \\
\cmidrule(l){2-7}
& + CenterLoss    & \textbf{0.092} & 0.255 & 0.030 & 0.0010 & 77.1  \\
& + SupCon        & 0.313 & \textbf{0.729} & 0.030 & 0.0025 & 77.6  \\
& +  CE-Margin       & 0.183 & 0.470 & \textbf{0.018} & -0.0015 & 77.4  \\
& + Conf. Penalty  & 0.181 & 0.479 & 0.629 & \textbf{0.0207} & 77.6  \\
\cmidrule(l){2-7}
& + PointCRO (Ours) & 0.258 & 0.715 & 0.031 & 0.0053 & \textbf{78.6}  \\
\bottomrule
\end{tabular}
}
\end{table}

Modeling prediction-state-aware class competition explicitly poses three challenges. First, class competition varies across points and training stages, motivating prediction-state-dependent optimization signals for the ground-truth and competing incorrect classes. Second, point-level correction is inherently relative. Increasing the ground-truth (G.T.) response may be insufficient when TopWrong remains dominant, whereas uniformly suppressing non-G.T. classes can over-constrain the output distribution and distort inter-class relationships. Third, although output-space objectives influence representation learning through backpropagation, they do not explicitly specify how class-competition preferences should guide pairwise feature relations. This motivates complementing output-space relative optimization with explicit, competition-aware feature regularization.

To address these challenges, we propose PointCRO, a dual-space framework that shifts optimization from generic surrogate adjustment to prediction-state-aware point-level class competition. In the output space, Class-Group Relative Optimization (CGRO) formulates the class predictions of each point as a competition group and assigns competition-aware relative rewards according to their current prediction roles. This enables CGRO to directly rebalance the responses of the G.T., the TopWrong, and the remaining classes, thereby correcting unfavorable prediction states rather than indirectly optimizing generic output statistics. In the feature space, Reward-guided Feature-level Kullback--Leibler (RFKL) regularization transfers these reward-induced preferences to pairwise feature relations, encouraging the representation structure to support the same correction direction and providing a feature-level anchor for more stable prediction correction. By coupling output-space competition correction with reward-guided representation regularization, PointCRO explicitly aligns optimization with point-wise prediction errors and reduces the mismatch between surrogate regularization gains and actual segmentation improvements. Our contributions are summarized as follows:
\begin{itemize}
\item We propose PointCRO, a dual-space fine-tuning framework for prediction-state-aware point-level class competition modeling. It explicitly characterizes the competition among the ground-truth class, the most competitive incorrect class, and the remaining classes.
\item We introduce CGRO in the output space and RFKL regularization in the feature space. CGRO performs state-dependent relative optimization over the class competition of each point, while RFKL propagates competition-aware preferences to pairwise feature relations, providing representation-level support for more stable prediction correction.
\item Extensive experiments on standard point cloud semantic segmentation benchmarks demonstrate that PointCRO consistently improves segmentation performance over conventional regularization methods based on feature geometry or output distributions.
\end{itemize}

\section{Related Work}

\paragraph{Point Cloud Semantic Segmentation.}
Existing point cloud semantic segmentation methods have progressively evolved from direct point-based modeling to sparse voxel processing and attention-based contextual learning. Point-based methods \citep{zhang_point-m2ae_2022,zhang_towards_2025,ma_rethinking_2022,yin_point_2024,li_general_2024,deng_pointvector_2023,zha_towards_2024,zou_improved_2024,qu_end--end_2025,su_ri-mae_2025,wu_samble_2025,zha_point_2025,peng_oa-cnns_2024,zha2025exploring,zeng_deepla-net_2025} directly operate on unordered point sets and learn hierarchical representations through local neighborhood aggregation and geometric feature extraction. Sparse-convolution and point–voxel methods \citep{8953494,zhu2021cylindrical,10203060,feng2024lsk3dnet,zhang_generative_2025} organize irregular point clouds into computationally efficient sparse structures, enabling large-scale scene understanding through multi-scale spatial aggregation. More recently, Transformer-based \citep{vaswani_attention_2017,zhao_point_2021,park_fast_2022,park_self-positioning_2023,chen_pointgpt_2023,Wang2023OctFormer,xin_2023_CVPR,wu_point_2022,wu_point_2024,wu_sonata_2025,yilmaz2026volt,yang_swin3d_2025,han_all_2025,yuelitept2026} and Mamba-based \citep{gu_mamba_2024,han_mamba3d_2024,liang_pointmamba_2024,wang_pointramba_2024,zeng_mambamos_2024,zhang_point_2025,li_feast_2025,li_pamba_2025,yu2026pointcsp,bahri_spectral_2025} architectures have further enhanced hierarchical partitioning and long-range contextual modeling, allowing complex spatial dependencies to be captured in both indoor and outdoor scenes. 

\paragraph{Distribution- and Feature-Level Regularization.}
Distribution-level methods regularize output probabilities or supervision signals through entropy minimization (EntropyMin) \citep{grandvalet2004semi}, confidence penalty (Conf. Penalty) \citep{Gabriel_2017_ICLR}, probability L2 regularization (ProbL2), and cross-entropy margin regularization (CE-Margin) \citep{liu_ICML_1026}, targeting output smoothness, confidence calibration, distributional stability, or class margins. Feature-level methods, including center loss (CenterLoss), triplet margin loss (TripletMargin) \citep{schroff2015facenet}, supervised contrastive learning (SupCon), and prototype contrastive learning (ProtoCon) \citep{li2021prototypical}, impose geometric constraints to encourage intra-class compactness, inter-class separability, or prototype-based alignment. Despite their effectiveness, these proxy objectives offer limited explicit modeling of point-wise prediction states and G.T.–TopWrong competition. PointCRO organizes point-wise class predictions into competition groups and couples output-space relative optimization with reward-guided feature regularization to support targeted point-level error correction.

\section{Method}

\noindent \textbf{Overview.}
Given an input point cloud $\sP={(\vx_j,y_j)}_{j=1}^{N}$, where $\vx_j\in\R^{d}$ denotes the $j$-th point, $y_j\in{1,\dots,C}$ denotes its ground-truth (G.T.) semantic label, and $N$ is the number of points, a point cloud segmentation network $f(\cdot;\vtheta)$ predicts point-wise logits $\vz_j\in\R^{C}$ and probabilities $\vp_j=\operatorname{softmax}(\vz_j)$. Let $\vh_j$ denote the feature representation immediately preceding the segmentation head. PointCRO is a fine-tuning framework that augments the standard segmentation objective with two complementary components: CGRO in the output space and RFKL regularization in the feature space. CGRO models the class predictions of each point as a competition group and performs prediction-state-aware relative optimization among the G.T., TopWrong, and remaining classes. RFKL further transfers the resulting competition-aware preferences to the representation space, encouraging pre-head features to support stable point-level prediction correction.

\subsection{Class-Group Relative Optimization (CGRO)}

To explicitly model point-wise class competition in the output space, we introduce CGRO. For each point, CGRO treats its $C$ class predictions as a competition group, enabling relative optimization over the ground-truth class and competing incorrect classes. Let $\sC={1,\dots,C}$ denote the semantic class set. To obtain a stable reference for characterizing the competition state, we maintain an epoch-level reference model. At the beginning of each epoch $e$, the reference parameters are synchronized as $\theta_{\mathrm{old}}^{(e)}\leftarrow\theta^{(e-1)}$ and remain fixed throughout the epoch, where $\theta^{(e-1)}$ denotes the model parameters from the preceding epoch. The corresponding reference prediction for point $j$ is
\begin{equation}
\vp_j^{\mathrm{old}}
=
\operatorname{sg}\!\left[
\operatorname{softmax}
\left(
f(\vx_j;\theta_{\mathrm{old}}^{(e)})
\right)
\right],
\end{equation}
where $\operatorname{sg}(\cdot)$ denotes the stop-gradient operation. We first characterize the local competition between the G.T. class and TopWrong class through their probability margin:
\begin{equation}
    m_j
    =
    p_{j,y_j}^{\mathrm{old}}
    -
    p_{j,c_j^{-}}^{\mathrm{old}},
    \quad
    c_j^{-}
    =
    \underset{c\in\sC,\,c\neq y_j}{\operatorname{argmax}}
    \; p_{j,c}^{\mathrm{old}} .
\label{eq:top_wrong_margin}
\end{equation}
Here, $m_j$ characterizes the G.T.--TopWrong competition under the reference
model. A smaller margin indicates stronger competition, while $m_j<0$
indicates that the reference model misclassifies point $j$.
Accordingly, we define the margin-aware factor as
\begin{equation}
    g_j
    =
    \frac{
        \left[\tau-m_j\right]_{+}
    }{
        \tau+\epsilon
    },
\end{equation}
where $\tau$ is the margin threshold, $\epsilon$ is a small constant for numerical stability, and $[\cdot]_+$ denotes the positive part. Thus, $g_j$ assigns greater emphasis to points exhibiting stronger G.T.--TopWrong competition. We further characterize the G.T. confidence through
\begin{equation}
    \eta_j^{\mathrm{conf}}
    =
    1-p_{j,y_j}^{\mathrm{old}},
\end{equation}
where a larger $\eta_j^{\mathrm{conf}}$ indicates lower confidence in the G.T. prediction.
By jointly incorporating the confidence and competition states, the positive
reward for the G.T. class is defined as
\begin{equation}
    R_{j,y_j}^{+}
    =
    b
    \left[
        1+
        \lambda_{\mathrm{state}}
        \left(
            \eta_j^{\mathrm{conf}}+g_j
        \right)
    \right].
\end{equation}
where $b$ controls the relative scale of the G.T. reward with respect to the incorrect-class rewards, and $\lambda_{\mathrm{state}}$ controls the joint prediction-state-aware amplification induced by G.T. confidence and G.T.--TopWrong competition within the positive reward formulation.

For incorrect classes, CGRO assigns negative rewards that emphasize dominant
or high-confidence competing predictions.
For each $c\neq y_j$, we define
\begin{equation}
    W_{j,c}
    =
    \lambda_{\mathrm{neg}}
    \1_{\{c=c_j^{-}\}}
    \left(
        1+
        \1_{\{p_{j,c_j^{-}}^{\mathrm{old}}>t_{\mathrm{fp}}\}}
    \right),
    \qquad c\neq y_j,
\end{equation}
where $\lambda_{\mathrm{neg}}$ controls the suppression strength of the TopWrong class, and $t_{\mathrm{fp}}$ triggers an additional penalty when the dominant incorrect prediction has high confidence. Thus, the TopWrong class receives stronger suppression when its reference probability exceeds $t_{\mathrm{fp}}$. When an incorrect class is simultaneously the TopWrong class and exceeds $t_{\mathrm{fp}}$, the two indicators are additive, assigning stronger suppression to this dominant high-confidence competitor. The resulting negative reward is
\begin{equation}
R_{j,c}^{-}
=
-\,p_{j,c}^{\mathrm{old}}
\left(
    1+W_{j,c}g_j
\right),
\qquad c\neq y_j.
\label{eq:cgro_negative_reward}
\end{equation}
The class-wise reward is then defined as
\begin{equation}
R_{j,c}
=
\begin{cases}
R_{j,y_j}^{+}, & c=y_j,\\
R_{j,c}^{-},   & c\neq y_j.
\end{cases}
\label{eq:cgro_reward}
\end{equation}
To obtain a point-wise relative learning signal that reflects intra-group class preferences, we normalize the class-wise rewards within each competition group:
\begin{equation}
    A_{j,c}
    =
    \frac{
        R_{j,c}-\mu_j
    }{
        \sigma_j+\epsilon
    },
    \quad
    \mu_j
    =
    \frac{1}{C}
    \sum_{c\in\sC}
    R_{j,c},
    \quad
    \sigma_j
    =
    \sqrt{
        \frac{1}{C}
        \sum_{c\in\sC}
        \left(
            R_{j,c}-\mu_j
        \right)^2
    } .
\label{eq:cgro_advantage}
\end{equation}
Here, $A_{j,c}$ denotes the relative advantage of class $c$ within the competition group of point $j$. The normalization removes point-dependent reward scales while preserving within-group class preferences under varying point-specific reward magnitudes, such that CGRO operates on relative competition rather than the absolute magnitude of raw rewards. In particular,
\begin{equation}
A_{j,y_j}-A_{j,c_j^-}
=
\frac{
    R_{j,y_j}-R_{j,c_j^-}
}{
    \sigma_j+\epsilon
},
\end{equation}
showing that the G.T.--TopWrong preference is retained after normalization. We then measure the change of each point-class probability relative to the reference prediction:
\begin{equation}
\rho_{j,c}(\theta)
=
\exp\!\left(
    \log[p_{j,c}(\theta)+\epsilon]
    -
    \log[p_{j,c}^{\mathrm{old}}+\epsilon]
\right).
\label{eq:probability_ratio}
\end{equation}
Since $\theta_{\mathrm{old}}^{(e)}$ remains fixed while $\theta$ is updated, $\rho_{j,c}(\theta)$ can deviate from one within each epoch. CGRO treats the complete semantic class set of each point as a deterministic competition group and therefore applies uniform outer weighting across classes. Their prediction-state-aware optimization priorities are instead encoded by the relative advantages $A_{j,c}$, allowing the objective to model class competition without additional weighting by the reference probabilities.
\begin{equation}
\mathcal{L}_{\mathrm{CGRO}}
=
-
\frac{1}{N C}
\sum_{j=1}^{N}
\sum_{c\in\sC}
\min
\left(
    \rho_{j,c}(\vtheta) A_{j,c},
    \operatorname{clip}
    \left(
        \rho_{j,c}(\vtheta),
        1-\epsilon_{\rho},
        1+\epsilon_{\rho}
    \right)
    A_{j,c}
\right),
\label{eq:cgro_loss}
\end{equation}
where $\epsilon_{\rho}$ determines the probability-ratio clipping range.
The resulting relative advantages encode competition-aware preferences among
the G.T., TopWrong, and remaining classes, while clipping limits excessive
updates beyond the range permitted by the corresponding advantage.

\subsection{Reward-guided Feature-level Kullback--Leibler (RFKL) Regularization}

CGRO explicitly regulates point-wise class competition in the output space, but does not directly constrain the feature geometry supporting these prediction corrections. We therefore introduce RFKL to propagate the competition-aware preferences into the pre-head representation space to support more stable prediction correction. Based on the group-relative advantages derived by CGRO, we define the reward-guided correction-demand score of point $j$ as
\begin{equation}
    d_j
    =
    \operatorname{sg}
    \left(
        A_{j,y_j}
        -
        A_{j,c_j^{-}}
    \right),
    \label{eq:rfkl_difficulty}
\end{equation}
where $d_j$ measures the reward-derived correction demand associated with the
G.T.--TopWrong competition.
We normalize this score over the point features used by RFKL in the current
mini-batch:
\begin{equation}
    \widetilde{d}_j
    =
    \operatorname{clip}
    \left(
        \frac{
            d_j-\mu_d
        }{
            \sigma_d+\epsilon
        },
        -d_{\max},
        d_{\max}
    \right),
    \quad
    \mu_d
    =
    \frac{1}{N_f}
    \sum_{j=1}^{N_f}
    d_j,
    \quad
    \sigma_d
    =
    \sqrt{
        \frac{1}{N_f}
        \sum_{j=1}^{N_f}
        \left(
            d_j-\mu_d
        \right)^2
    } .
    \label{eq:rfkl_normalized_difficulty}
\end{equation}
Here, $N_f$ denotes the number of uniformly sampled point features used by RFKL in the current mini-batch, and $d_{\max}$ limits extreme normalized correction-demand scores to reduce the influence of outliers. Since softmax is shift-invariant, subtracting $\mu_d$ does not alter the unclipped relative weights and serves only to center the scores for symmetric clipping.

For each valid anchor $i$ with $|\sP(i)|>0$, we construct the reward-guided
reference distribution
\begin{equation}
    q_{\mathrm{norm}}(j\mid i)
    =
    \frac{
        \1_{\{j\in\sP(i)\}}
        \exp
        \left(
            -\operatorname{sg}
            \left(
                \widetilde{d}_j
            \right)
        \right)
    }{
        \sum_{a\in\sP(i)}
        \exp
        \left(
            -\operatorname{sg}
            \left(
                \widetilde{d}_a
            \right)
        \right)
    },
    \label{eq:rfkl_reference_distribution}
\end{equation}
where $\sP(i)=\{j\mid y_j=y_i,\,j\neq i\}$ denotes the intra-class reference set for anchor $i$. Since the exponential weight decreases with $\widetilde{d}_j$, intra-class points with lower correction demand receive larger reference weights, thereby emphasizing reward-preferred references during feature alignment.

Next, we construct a feature-induced distribution from the pre-head point features to capture local representation relationships among points. Let $s_{i,j}$ denote the cosine similarity between $\vh_i$ and $\vh_j$. The probability of assigning point $j$ as a feature-space neighbor of anchor $i$ is defined as
\begin{equation}
    p_{\vtheta}^{f}(j\mid i)
    =
    \frac{
        \exp
        \left(
            s_{i,j}/\tau_f
        \right)
    }{
        \sum_{a\neq i}
        \exp
        \left(
            s_{i,a}/\tau_f
        \right)
    },
    \qquad
    j\neq i,
    \label{eq:rfkl_feature_distribution}
\end{equation}
where $\tau_f$ is the feature temperature controlling the sharpness of the feature-induced neighbor distribution. RFKL aligns the feature-induced distribution with the reward-guided reference distribution to enforce reward-consistent neighborhood structure by minimizing
\begin{equation}
    \mathcal{L}_{\mathrm{RFKL}}
    =
    \frac{1}{|\sI^{+}|}
    \sum_{i\in\sI^{+}}
    \KL
    \left(
        \{q_{\mathrm{norm}}(j\mid i)\}_{j\neq i}
        \Vert
        \{p_{\vtheta}^{f}(j\mid i)\}_{j\neq i}
    \right),
    \label{eq:rfkl_loss}
\end{equation}
where
$\sI^{+}=\{i\mid |\sP(i)|>0\}$
denotes the set of valid anchors with at least one intra-class reference.

Minimizing $\KL(q_{\mathrm{norm}}|p_{\vtheta}^{f})$ encourages the feature-induced distribution to favor reward-preferred intra-class references. Since the reference distribution is detached from gradient computation, RFKL is gradient-equivalent to a weighted supervised contrastive objective during representation optimization. Its distinction lies in deriving the reference weights from class-relative advantages, thereby incorporating output-space competition information into feature-space regularization.

\subsection{Overall Fine-tuning Objective}
\label{sec:overall_objective}

PointCRO augments the baseline segmentation objective with the CGRO and RFKL
objectives:
\begin{equation}
    \mathcal{L}_{\mathrm{total}}
    =
    \mathcal{L}_{\mathrm{seg}}
    +
    \lambda_{\mathrm{cgro}}
    \mathcal{L}_{\mathrm{CGRO}}
    +
    \lambda_{\mathrm{rfkl}}
    \mathcal{L}_{\mathrm{RFKL}},
    \label{eq:total_loss}
\end{equation}
where $\mathcal{L}_{\mathrm{seg}}$ denotes the baseline segmentation loss,
and $\lambda_{\mathrm{cgro}}$ and $\lambda_{\mathrm{rfkl}}$ control the
contributions of the output-space and feature-space objectives, respectively.
Together, CGRO and RFKL provide complementary prediction- and
representation-level supervision for point-level error correction.

\begin{table}[t]
\centering
\begin{minipage}[t]{0.59\linewidth}
\centering
\captionof{table}{
Indoor semantic segmentation mIoU (\%) results on ScanNetV2, ScanNet200, and ScanNet++. Our validation results are reported as mean$\pm$std over three runs.
}
\label{tab:indoor_semantic_segmentation}
\setlength{\tabcolsep}{1pt}
\begin{tabular}{lcccc}
\toprule
\multirow{2}{*}{Method} 
& ScanNetV2 
& ScanNet200 
& \multicolumn{2}{c}{ScanNet++} \\
\cmidrule(lr){2-2} \cmidrule(lr){3-3} \cmidrule(lr){4-5}
& Val 
& Val 
& Val 
& Test \\
\midrule
OctFormer & 75.7 & 32.6 & -- & 46.0\\
MinkUNet & 72.3 & 25.0 & -- & 45.6 \\
PTV2 & 75.4 & 30.2 & -- & 44.5 \\

PTV3 & 77.6 & 35.2 & 42.1 & 48.8 \\
LSK3DNet & 75.7 & 33.1 & -- & -- \\
\midrule
OACNN & 76.1 & -- & 45.8 & 47.1 \\
\quad + PointCRO 
& \textbf{76.4} {\scriptsize(±0.1)} 
& -- 
& \textbf{46.1} {\scriptsize(±0.1)} 
& -- \\

VOLT-S 
& 77.3 
& 36.1 
& 50.2 
& 49.3 \\

\quad + PointCRO 
& \textbf{78.6} {\scriptsize(±0.1)} 
& \textbf{36.4} {\scriptsize(±0.1)} 
& \textbf{51.2} {\scriptsize(±0.2)} 
& \textbf{49.8} \\
\bottomrule
\end{tabular}
\end{minipage}
\hfill
\begin{minipage}[t]{0.39\linewidth}
\centering
\captionof{table}{
Indoor semantic segmentation mIoU (\%) results on S3DIS. Our validation results are reported as mean$\pm$std over three runs.
}
\label{tab:S3DIS}
\setlength{\tabcolsep}{2.0pt}
\begin{tabular}{lcc}
\toprule
Method & Area 5 & 6-fold \\
\midrule
PTV3                & 73.4 & 77.7 \\
HPENet              & 72.7 & 78.7 \\
PDNet-XXL           & 72.3 & 78.3 \\
DeepLA-120          & 75.7 & 79.8 \\
Sonata              & 76.0 & 82.3 \\
VDG                 & 71.5 & 73.2 \\
\midrule
CamPoint            & 83.3 & --   \\
\quad + PointCRO    & \textbf{83.6} {\scriptsize(±0.2)} & --   \\
PointMC             & 83.6 & 87.4   \\
\quad + PointCRO    & \textbf{84.1} {\scriptsize(±0.1)}  & \textbf{87.8} {\scriptsize(±0.0)}   \\
\bottomrule
\end{tabular}
\end{minipage}

\end{table}

\section{Experiments}
\noindent \textbf{Implementation Details.}
We evaluate PointCRO on multiple point cloud segmentation backbones to assess its effectiveness and compatibility. The model is optimized using AdamW \citep{loshchilov_decoupled_2017} with cosine annealing \citep{loshchilov2016sgdr}. For fair comparison, we follow the original dataset splits and evaluation protocols without re-partitioning or joint training. At the beginning of each epoch, the reference model is synchronized with the current model and then frozen. Both models receive the same augmented input, and the updated model initializes the reference model for the next epoch. Our validation experiments are repeated three times with different random seeds, and mean$\pm$standard deviation is reported. For all fine-tuning comparisons, the baseline is initialized from the same checkpoint and optimized for the same number of epochs using only $\mathcal{L}_{\mathrm{seg}}$. Additional implementation details are provided in the Appendix.

\subsection{Main Results}

\noindent \textbf{Indoor semantic segmentation results.}
For indoor scene understanding, we evaluate PointCRO on four representative benchmarks: ScanNetV2, ScanNet200 \citep{rozenberszki2022language}, ScanNet++, and S3DIS \citep{armeni_3d_2016}.
ScanNetV2 contains 1,513 RGB-D indoor scenes and evaluates semantic segmentation over 20 classes, while ScanNet200 extends the same scans to 200 classes, introducing stronger fine-grained class confusion.
ScanNet++ provides higher-fidelity indoor reconstructions, and we follow its released semantic segmentation split with 956 scenes and 100 classes.
S3DIS is a benchmark for indoor scene parsing, featuring dense point cloud scans with rich semantic complexity, containing annotated point clouds from 6 areas with 13 semantic categories.

As reported in Tables~\ref{tab:indoor_semantic_segmentation} and~\ref{tab:S3DIS}, PointCRO improves multiple segmentation baselines across indoor benchmarks.
When applied to OACNN and VOLT-S, PointCRO consistently improves the evaluated indoor settings. In particular, VOLT-S exhibits gains across ScanNetV2, ScanNet200, and ScanNet++, while OACNN improves on the benchmarks for which results are available.
When applied to CamPoint and PointMC on S3DIS, PointCRO also improves the corresponding baselines under different evaluation protocols.
These results indicate that the effectiveness of PointCRO is not tied to a specific network architecture or indoor benchmark. Its consistent improvements across different backbones, datasets, and evaluation protocols suggest that prediction-state-aware class competition provides a transferable optimization signal beyond a particular model design or data distribution. Moreover, PointCRO operates entirely at the fine-tuning stage without modifying the underlying segmentation architecture, allowing it to be readily integrated into existing point cloud segmentation models. By directly regulating point-wise competition among the ground-truth, TopWrong, and remaining classes, PointCRO provides a task-aligned optimization objective that complements conventional segmentation supervision across diverse indoor scene understanding settings.

\noindent \textbf{Outdoor semantic segmentation results.}
To verify the generality of PointCRO, we apply it to two segmentation backbones, VOLT-S and LitePT-S, and evaluate the resulting models on three representative outdoor LiDAR semantic segmentation benchmarks. Specifically, we conduct experiments on nuScenes~\citep{nuscenes}, SemanticKITTI~\citep{behley2019iccv}, and Waymo~\citep{sun2020scalability}. nuScenes provides multi-sensor autonomous driving data with point-level LiDAR semantic annotations in diverse urban scenarios. SemanticKITTI extends the KITTI odometry benchmark with dense point-wise labels for LiDAR-based urban scene understanding. Waymo contains large-scale, high-quality LiDAR sequences collected from complex driving environments.

As shown in Table~\ref{tab:outdoor_semantic_segmentation}, integrating PointCRO consistently improves the corresponding baselines under the available outdoor evaluation settings. When applied to VOLT-S, PointCRO brings stable gains across all three benchmarks, indicating that the proposed competition-aware optimization remains effective beyond indoor scene understanding. When applied to LitePT-S, PointCRO further improves an already strong baseline, indicating that its benefit is complementary to strong backbone representations rather than dependent on limited model capacity. More importantly, the consistent gains from indoor RGB-D point clouds to outdoor LiDAR scenes suggest that PointCRO is not tied to a particular geometric density or scene distribution. Instead, its effectiveness appears to stem from directly regulating prediction-state-aware class competition, a mechanism that remains relevant across substantially different point cloud segmentation regimes.

\begin{table}[t]
\centering
\begin{minipage}[t]{0.52\linewidth}
\centering
\caption{
Outdoor semantic segmentation mIoU (\%) results  on the validation sets of nuScenes, SemanticKITTI, and Waymo. Our validation results are reported as mean$\pm$std over three runs.
}
\label{tab:outdoor_semantic_segmentation}
\setlength{\tabcolsep}{1pt}
\begin{tabular}{lccc}
\toprule
Method 
& nuScenes 
& SemanticKITTI 
& Waymo \\
\midrule
SphereFormer        & 78.4 & 67.8 & 69.9 \\
LSK3DNet            & 80.1 & 70.2 & --   \\
PTv2                & 80.2 & 70.3 & 70.6 \\
PTv3                & 80.4 & 69.1 & 71.3 \\
\midrule
VOLT-S              & 81.1 & 70.3 & 71.2 \\
\quad + PointCRO    
& \textbf{81.7}{\scriptsize(±0.2)} 
& \textbf{70.7}{\scriptsize(±0.1)} 
& \textbf{71.8}{\scriptsize(±0.1)} \\
LitePT-S            & 82.2 & --   & 73.1 \\
\quad + PointCRO    & \textbf{82.5}{\scriptsize(±0.1)}   & --   & \textbf{73.3}{\scriptsize(±0.1)}   \\
\bottomrule
\end{tabular}
\end{minipage}
\hfill
\begin{minipage}[t]{0.45\linewidth}
\centering
\captionof{table}{
Ablation study of PointCRO.
For the RFKL-only variant, $\lambda_{\mathrm{cgro}}=0$, while the CGRO-derived reward and advantage are retained only for constructing the reward-guided reference distribution.
UFKL denotes a uniform feature-level KL regularization without reward-guided reference weighting.
}
\label{tab:core_ablation}
\setlength{\tabcolsep}{2pt}
\begin{tabular}{lccc}
\toprule
Method & mIoU $\uparrow$ & mAcc $\uparrow$ & OA $\uparrow$ \\
\midrule
VOLT-S Baseline & 77.3 & 85.4 & 91.8 \\
+ CGRO & 77.9 & 85.6 & 92.0 \\
+ RFKL only & 78.1 & 86.3 & 92.0 \\
+ CGRO + UFKL & 78.2 & 86.2 & 92.1 \\
+ PointCRO & \textbf{78.6} & \textbf{86.6} & \textbf{92.2} \\
\bottomrule
\end{tabular}
\end{minipage}

\end{table}

\subsection{Ablation Studies and Diagnostic Analysis}

We conduct comprehensive ablation and diagnostic analyses on the VOLT-S baseline to examine PointCRO from four complementary perspectives. First, we evaluate the contributions of its core components. Second, we analyze the individual terms in the CGRO reward design. Third, we investigate the role of the class-wise relative optimization formulation, including group normalization and probability-ratio clipping. Finally, we examine feature-support changes associated with prediction correction to further characterize the representation-level behavior of PointCRO.

Table~\ref{tab:core_ablation} evaluates the core components of PointCRO. CGRO improves the baseline, supporting the effectiveness of prediction-state-aware class competition in the output space. For the RFKL-only variant, we set $\lambda_{\mathrm{cgro}}=0$ and retain the CGRO-derived rewards and advantages solely for constructing the reward-guided reference distribution. Its improvement over the baseline shows that reward-guided feature regularization provides effective representation-level support. Combining CGRO with UFKL further improves performance, while replacing UFKL with RFKL increases mIoU from 78.2\% to 78.6\% under the same CGRO objective, indicating the benefit of competition-aware reference weighting over uniform intra-class weighting. These results validate the complementary contributions of output-space relative optimization and reward-guided feature-space regularization.

Table~\ref{tab:reward_ablation} examines the individual components of the CGRO reward design. Removing the confidence-aware term decreases mIoU from 78.6\% to 78.3\%, indicating that G.T. confidence provides a complementary signal for prediction-state modeling. Removing the margin-aware term causes the largest degradation to 77.3\%, highlighting the importance of explicitly modeling G.T.--TopWrong competition. Excluding TopWrong modeling also reduces mIoU to 78.1\%, supporting the explicit treatment of the dominant incorrect competitor. The results show that CGRO benefits from jointly modeling G.T. confidence, local class competition, and targeted suppression of competing incorrect classes.

\begin{table*}[t]
\centering
\begin{minipage}[t]{0.48\linewidth}
\centering
\captionof{table}{
Ablation study on the CGRO reward design. Each part aids performance, showing that PointCRO benefits from adaptive G.T. enhancement, margin-aware competition modeling, and wrong-class suppression.
}
\label{tab:reward_ablation}
\setlength{\tabcolsep}{3pt}
\begin{tabular}{lccc}
\toprule
Method & mIoU $\uparrow$ & mAcc $\uparrow$ & OA $\uparrow$ \\
\midrule
PointCRO & \textbf{78.6} & \textbf{86.6} & \textbf{92.2} \\
- Confidence-aware & 78.3 & 86.6 & 92.1 \\
- Wrong supp. & 78.3 & 86.2 & 92.1 \\
- TopWrong & 78.1 & 86.5 & 91.9 \\
- Margin-aware & 77.6 & 85.6 & 91.9 \\
\bottomrule
\end{tabular}
\end{minipage}
\hfill
\begin{minipage}[t]{0.48\linewidth}
\centering
\captionof{table}{
Ablation of the PointCRO objective. RWCE replaces CGRO with scalar point-wise CE reweighting using the same reference prediction-state information, while retaining RFKL to isolate differences in optimization.
}
\label{tab:reward_ablation_2}
\setlength{\tabcolsep}{1pt}
\begin{tabular}{lccc}
\toprule
Method & mIoU $\uparrow$ & mAcc $\uparrow$ & OA $\uparrow$ \\
\midrule
VOLT-S Baseline & 77.3 & 85.4 & 91.8 \\
+ RWCE+RFKL     & 78.1 & 86.2 & 92.1 \\
+ PointCRO w/o norm & 78.1 & 86.6 & 92.0 \\
+ PointCRO w/o clip & 78.1 & 86.4 & 92.1 \\
+ PointCRO & \textbf{78.6} & \textbf{86.6} & \textbf{92.2} \\
\bottomrule
\end{tabular}
\end{minipage}
\end{table*}

Table~\ref{tab:reward_ablation_2} evaluates the CGRO optimization formulation. With RFKL retained, replacing scalar point-wise RWCE with CGRO improves mIoU from 78.1\% to 78.6\%, indicating the benefit of class-wise relative optimization under the same reference-derived prediction-state information. Removing group-relative normalization or probability-ratio clipping reduces mIoU to 78.1\%, supporting the contributions of both components to the complete CGRO formulation.

Table~\ref{tab:feature_support} analyzes feature-support changes relative to the baseline for all methods on the same set of points corrected by CGRO. PointCRO exhibits a substantially larger increase in same-class similarity than CGRO and CGRO + UFKL, while achieving a G.T.--TopWrong feature-support margin improvement comparable to CGRO + UFKL. The stronger intra-class feature support and improved relative separation from the dominant incorrect competitor on this shared point set are consistent with the intended output-to-feature correction pathway. More analysis are provided in Appendix~\ref{app:feature_support_analysis}.

\subsection{Comparison with Conventional Regularization}

\begin{table}[t]
\centering
\caption{
Bucket-wise point-level transition analysis on ScanNetV2.
Corr. and Deg. denote conditional transition rates within their corresponding
margin buckets. The overall correction and degradation rates are normalized
by all evaluated points, and Net Change is computed as their difference.
The margin is defined as $m=p_{\mathrm{G.T.}}-p_{\mathrm{TopWrong}}$.
All values are reported in percentage.
}
\label{tab:bucket_transition}
\begin{tabular}{lccccc}
\toprule
\multirow{2}{*}{Method} 
& Corr. $\uparrow$
& \multicolumn{3}{c}{Deg. $\downarrow$}
& Net Change $\uparrow$ \\
\cmidrule(lr){2-2} \cmidrule(lr){3-5} \cmidrule(lr){6-6}
& $m\leq0$
& $0<m\leq0.1$
& $0.1<m\leq0.3$
& $m>0.3$
& Overall \\
\midrule
+ TripletMargin & 18.45 & 41.64 & 28.93 & 0.83 & +0.15 \\
+ SupCon & 18.52 & 40.38 & 26.95 & 0.93 & +0.10 \\
+ ProtoCon & 16.78 & 41.95 & 27.61 & 0.82 & +0.04 \\
+ CenterLoss & 16.81 & 41.62 & 27.93 & 0.95 & -0.08 \\
\midrule
+ ProbL2 & 19.44 & 41.06 & 27.24 & 1.02 & +0.08 \\
+ EntropyMin & 17.25 & 44.00 & 30.27 & 0.98 & -0.12 \\
+ Conf. Penalty & 19.49 & 41.69 & 29.00 & 0.99 & +0.09 \\
+  CE-Margin & \textbf{20.61} & 41.05 & 30.97 & 1.22 & -0.04 \\
\midrule
+ PointCRO & 18.77 & \textbf{38.52} & \textbf{23.95} & \textbf{0.59} & \textbf{+0.48} \\
\bottomrule
\end{tabular}
\end{table}


To analyze point-level correction behavior, we compare PointCRO with eight regularization strategies using the same VOLT-S baseline on ScanNetV2.
Table~\ref{tab:bucket_transition} reports prediction transitions between the baseline and fine-tuned models, with points grouped by their baseline G.T.–TopWrong probability margins.
This analysis examines the balance between correcting initially misclassified points and preserving initially correct predictions.
Although some conventional regularizers achieve higher correction rates on initially misclassified points, they also exhibit greater degradation of initially correct predictions, particularly in low-margin buckets.
For example,  CE-Margin achieves the highest correction rate in the $m\leq0$ bucket, but its greater degradation across all initially correct buckets produces a negative overall net change.
PointCRO achieves the lowest degradation rates across these buckets and the largest net gain in overall point accuracy among the evaluated methods.
Net change measures the difference between correction and degradation rates, both normalized by the number of evaluated points.
These endpoint comparisons support an empirical advantage of PointCRO in balancing error correction with preservation of initially correct predictions under the evaluated fine-tuning setting.
The full diagnostics are provided in Appendix Table~\ref{tab:full_bucket_diagnostics_scannet}.

\begin{figure}[t]
\centering

\begin{minipage}[t]{0.63\linewidth}
    \vspace{0pt}
    \centering

    \includegraphics[
        width=\linewidth
    ]{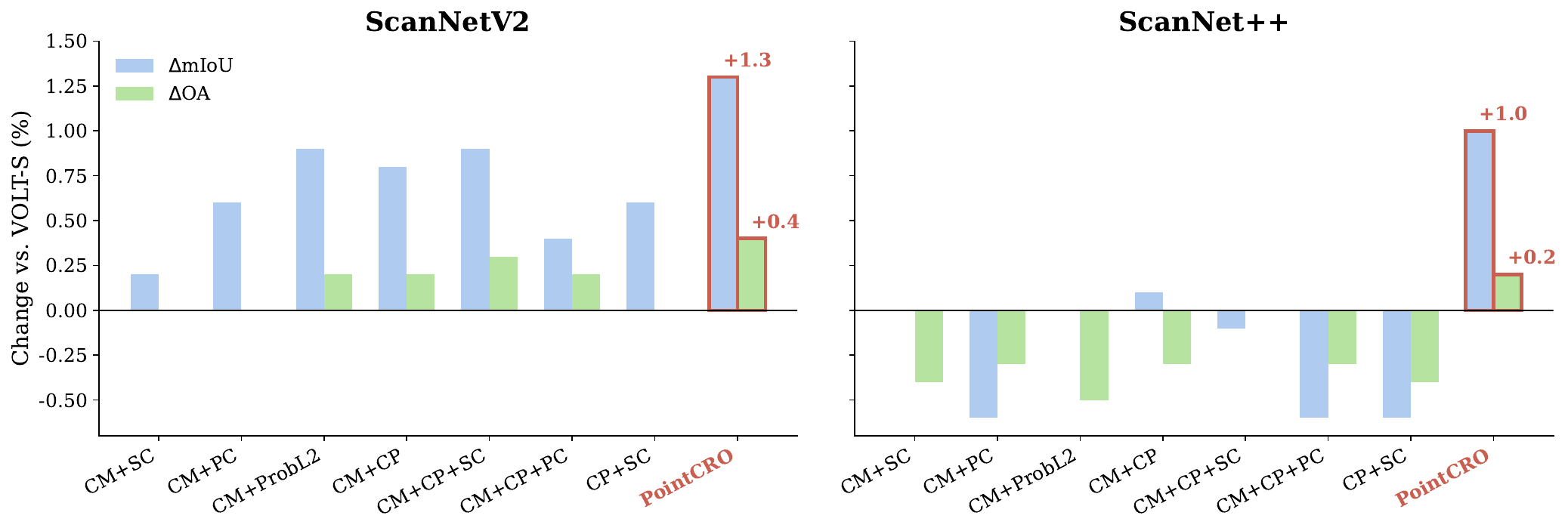}

    \captionof{figure}{
    Comparison with combinations of conventional feature- and
    output-space regularizers on ScanNetV2 and ScanNet++.
    CM, CP, SC, PC denote CE-Margin, Confidence Penalty,
    SupCon, ProtoCon, respectively.
    }
    \label{fig:regularization_combinations}
\end{minipage}
\hfill
\begin{minipage}[t]{0.35\linewidth}
    \vspace{0pt}
    \centering
    \captionof{table}{
Feature-support changes for all methods on the same set of points corrected by CGRO.
$\Delta S_{\mathrm{G.T.}}$ and $\Delta M_{\mathrm{feat}}$ denote the average changes in same-class similarity and the G.T.--TopWrong feature-support margin.
    }
    \label{tab:feature_support}

    \setlength{\tabcolsep}{1pt}
    \resizebox{\linewidth}{!}{
    \begin{tabular}{lcc}
        \toprule
        Method
        & $\Delta S_{\mathrm{G.T.}}\uparrow$
        & $\Delta M_{\mathrm{feat}}\uparrow$ \\
        \midrule
        CGRO
        & +0.058
        & +0.148 \\
        CGRO + UFKL
        & -0.001
        & +0.177 \\
        \textbf{PointCRO}
        & \textbf{+0.333}
        & \textbf{+0.182} \\
        \bottomrule
    \end{tabular}
    }
\end{minipage}
\end{figure}


Figure~\ref{fig:regularization_combinations} compares PointCRO with multiple combinations of conventional regularizers under the same baseline, isolating the contribution of the proposed method from that of simply stacking existing objectives. The evaluated combinations cover both output-space regularization, including  CE-Margin, Probability L2, and Confidence Penalty, and feature-space regularization, including SupCon and ProtoCon. Across the two datasets, these conventional combinations do not yield consistent gains over the baseline and can even reduce performance in more challenging settings, indicating that combining regularizers alone is insufficient to provide reliable improvements. In contrast, PointCRO consistently achieves the highest mIoU among all evaluated methods on both datasets. This consistent advantage under the same fine-tuning protocol provides direct empirical evidence that the improvement is attributable to the proposed formulation rather than to the number or type of regularization terms used. A detailed comparison with conventional hard-example, margin-based, and feature-space regularization objectives is provided in Appendix~\ref{app:relation_regularization}, further clarifying the conceptual and formulation differences between PointCRO and these alternatives.

\section{Conclusion}
This study introduces PointCRO, a class-competition relative optimization framework for point cloud semantic segmentation. By explicitly modeling the prediction-state-aware competition among the ground-truth class, the TopWrong class, and other incorrect classes, PointCRO shifts the optimization objective from generic proxy regularization toward direct point-level error correction. Specifically, CGRO regulates class competition in the output space, while RFKL transfers the reward-guided correction signal to the representation space to provide targeted feature-level support. Extensive experiments across multiple indoor and outdoor benchmarks demonstrate the effectiveness and generality of PointCRO, consistently improving different segmentation backbones and outperforming conventional feature- and output-space regularization methods.

\subsection*{AI use statement}

We used generative AI tools to assist with manuscript writing and language polishing. All AI-assisted text was carefully reviewed and revised by the authors. LLM-generated code was verified and tested for correctness by two authors. We take responsibility for the final content of this work, including text, claims, and artifacts produced with the aid of generative AI.

\subsection*{Reproducibility statement}

Our work is designed to facilitate reproducibility. The proposed optimization scheme and its implementation details, including the optimization procedure and key training settings, are described in the main paper and supplementary material. Detailed descriptions of the datasets, data preprocessing, and experimental protocols are also provided in the main paper and supplementary material. The source code will be publicly released upon acceptance to facilitate the reproduction and further evaluation of the reported results.


\subsubsection*{Acknowledgments}

This work was supported by the Guangxi Science and Technology Program (Grant No. 2025FNFN96856), the Science and Technology Development Fund of Macau Project 0140/2024/AGJ, 0084/2024/RIB2, 0096/2023/RIA2, and the AI Supercomputing Center of Macau University of Science and Technology (MUST). We also acknowledge the technical support provided by the Information Technology Development Office of MUST.

\bibliography{iclr2027_conference}
\bibliographystyle{iclr2027_conference}

\newpage
\appendix

\section{Appendix}

\subsection{Counterfactual Sensitivity Analysis of TopWrong Competition}

To examine the sensitivity of point-level prediction correction to the
dominant incorrect class, we conduct a post-hoc counterfactual intervention
analysis on initially misclassified baseline predictions without updating
the network parameters. Given an intervention set $\mathcal{S}_j$ and a fixed
total suppression budget $\delta$, the intervened logits are defined as
\begin{equation}
\widetilde{z}_{j,c}
=
\begin{cases}
z_{j,c}-\dfrac{\delta}{|\mathcal{S}_j|},
& c\in\mathcal{S}_j,\\
z_{j,c},
& c\notin\mathcal{S}_j.
\end{cases}
\label{eq:counterfactual_intervention}
\end{equation}
Accordingly, all intervention strategies share the same total suppression
budget, while the per-class perturbation magnitude depends on the number of
selected incorrect classes.

We compare four allocation strategies: suppressing a randomly selected
incorrect class, all incorrect classes, the top-three incorrect classes, or
TopWrong alone. As summarized in Table~\ref{tab:counterfactual_intervention},
concentrating the fixed suppression budget on TopWrong yields the highest
aggregate correction rate on both datasets across all evaluated budget levels. This result indicates that
baseline prediction errors are particularly sensitive to perturbations of the
dominant incorrect class, motivating its explicit treatment in PointCRO.
Importantly, because the fixed budget is distributed across the selected
classes, this analysis should be interpreted as a diagnostic study of
prediction sensitivity under different budget-allocation strategies rather
than as a controlled comparison of equal per-class perturbations. It therefore
does not establish the general optimality of TopWrong-only suppression or
characterize the updates induced during network training.

\begin{table}[h]
\centering
\caption{
Counterfactual intervention analysis on initially misclassified points.
Given an intervention set $\mathcal{S}_j$, a fixed total suppression budget
$\delta$ is uniformly allocated across the selected wrong classes, i.e.,
$\widetilde{z}_{j,c}=z_{j,c}-\delta/|\mathcal{S}_j|$ for
$c\in\mathcal{S}_j$.
We report the percentage of initially misclassified points corrected to the
G.T. class.
}
\label{tab:counterfactual_intervention}
\setlength{\tabcolsep}{3pt}
\begin{tabular}{lcccccc}
\toprule
\multirow{2}{*}{Intervention}
& \multicolumn{3}{c}{ScanNetV2}
& \multicolumn{3}{c}{ScanNet++} \\
\cmidrule(lr){2-4}
\cmidrule(lr){5-7}
& $\delta=0.1$
& $\delta=0.2$
& $\delta=0.5$
& $\delta=0.1$
& $\delta=0.2$
& $\delta=0.5$ \\
\midrule
No intervention
& 0.00 & 0.00 & 0.00
& 0.00 & 0.00 & 0.00 \\

Random-1 incorrect
& 0.15 & 0.29 & 0.70
& 0.03 & 0.05 & 0.13 \\

All incorrect classes
& 0.16 & 0.31 & 0.77
& 0.03 & 0.05 & 0.13 \\

Top-3 incorrect classes
& 0.98 & 1.95 & 4.75
& 0.85 & 1.71 & 4.31 \\

TopWrong only
& \textbf{2.87}
& \textbf{5.61}
& \textbf{13.23}
& \textbf{2.55}
& \textbf{5.11}
& \textbf{12.66} \\
\bottomrule
\end{tabular}
\end{table}

\subsection{Comparison between Conventional GRPO and PointCRO}

\begin{table}[t]
\centering
\caption{
Comparison between conventional GRPO and the proposed PointCRO.
PointCRO reformulates the group-relative principle for discriminative point cloud segmentation.
}
\label{tab:grpo_pointcro_diff}
\resizebox{\linewidth}{!}{
\begin{tabular}{lll}
\toprule
Aspect & Conventional GRPO & PointCRO / CGRO \\
\midrule
Task type 
& Generative policy optimization 
& Discriminative semantic segmentation \\

Group construction 
& Multiple sampled responses per query 
& Class predictions of each point \\

Optimization unit 
& Response-level sequence probability 
& Point-class probability \\

Reward interpretation
& Response-quality reward
& Prediction-state-aware correction signal \\

Competition modeling 
& Relative quality among responses 
& G.T., TopWrong, and other wrong-class competition \\

Stabilization 
& Group-normalized advantage and clipped ratio 
& Class-group advantage and clipped probability ratio \\

Feature-space support 
& Usually not considered 
& RFKL regularizes pre-head features \\
\bottomrule
\end{tabular}
}
\end{table}

As summarized in Table~\ref{tab:grpo_pointcro_diff}, conventional GRPO evaluates the quality of sampled responses, whereas CGRO constructs class-specific optimization scores from reference predictions. These scores define relative preferences among the semantic classes associated with each point. Specifically, CGRO assigns positive rewards to the G.T. class and negative rewards to incorrect classes, with additional penalties for TopWrong when the G.T.–TopWrong margin is insufficient. The confidence-aware and margin-aware terms adapt these raw rewards to the reference prediction state. Group normalization subtracts the mean reward across classes and divides by the standard deviation with a numerical stabilizer, producing zero-mean relative advantages while preserving class ordering. As the reference G.T. probability approaches one, the G.T. reward converges to its base value, and the incorrect-class rewards approach zero. These limiting behaviors characterize the raw reward construction and do not directly determine the magnitude of the resulting updates. In particular, this limit does not imply that the normalized advantages vanish, since they depend on the relative configuration of rewards within the class group. With rewards detached from gradient computation, CGRO guides class competition through relative advantages, while the logit gradients of the CGRO objective depend jointly on these advantages, the current and reference probabilities, and the active clipping branches.

\subsection{Definitions of Diagnostic Proxy Metrics}
\label{app:diagnostic_metrics}
Table~\ref{tab:motivation_dual_dataset} uses several feature- and output-space diagnostic metrics to examine whether improvements in commonly optimized surrogate properties are consistently associated with improvements in semantic segmentation performance. These metrics are used only for post-hoc analysis and are not included in the training objectives of PointCRO. All methods are evaluated on the same validation split, and the feature-based metrics are computed from the pre-head point representations used by the corresponding segmentation model.

\paragraph{Notation.}
For an evaluated model, let $\vh_i\in\mathbb{R}^{D}$ denote the pre-head feature of point $i$, $\vp_i\in\mathbb{R}^{C}$ denote its predicted class-probability vector, and $y_i$ denote its ground-truth semantic label. We first $\ell_2$-normalize the feature representation as
\begin{equation}
\bar{\vh}_i
=
\frac{\vh_i}
{\|\vh_i\|_2}.
\end{equation}
Let $\mathcal{I}_c={i\mid y_i=c}$ denote the set of evaluated points belonging to class $c$. The normalized feature prototype of class $c$ is defined as
\begin{equation}
\boldsymbol{\mu}_c
=
\frac{
\sum_{i\in\mathcal{I}_c}\bar{\vh}_i
}{
\left\|
\sum_{i\in\mathcal{I}_c}\bar{\vh}_i
\right\|_2
}.
\label{eq:diagnostic_prototype}
\end{equation}
For each point, we define its most competitive incorrect class, denoted as TopWrong, according to the model prediction:
\begin{equation}
c_i^{-}
=
\underset{c\neq y_i}{\operatorname{argmax}}
;p*{i,c}.
\label{eq:diagnostic_topwrong}
\end{equation}
Thus, all feature- and output-space diagnostics are evaluated with respect to the prediction state of the model being analyzed.

\paragraph{Intra-class compactness (Intra-Comp.).}
We quantify intra-class feature compactness by measuring the cosine distance between each point feature and its corresponding ground-truth class prototype:
\begin{equation}
D_{\mathrm{intra}}
=
\frac{1}{N}
\sum_{i=1}^{N}
\left(
1-
\bar{\vh}*i^{\top}
\boldsymbol{\mu}*{y_i}
\right).
\label{eq:intra_compactness}
\end{equation}
A smaller $D_{\mathrm{intra}}$ indicates that point features are more tightly concentrated around their ground-truth class prototypes. We report $D_{\mathrm{intra}}$ as \emph{Intra-Comp.} in Table~\ref{tab:motivation_dual_dataset}. This metric characterizes intra-class feature concentration but does not account for the location of competing classes; consequently, a lower intra-class dispersion does not necessarily imply improved semantic discrimination.

\paragraph{Feature-space competition margin (Feat. Margin).}
To characterize feature-level competition between the ground-truth class and the dominant incorrect prediction, we compute the difference between their prototype similarities:
\begin{equation}
m_i^{f}
=
\bar{\vh}*i^{\top}
\boldsymbol{\mu}*{y_i}
-
\bar{\vh}*i^{\top}
\boldsymbol{\mu}*{c_i^{-}} .
\label{eq:point_feature_margin}
\end{equation}
The dataset-level feature margin is then
\begin{equation}
M_{\mathrm{feat}}
=
\frac{1}{N}
\sum_{i=1}^{N}
m_i^{f}.
\label{eq:diagnostic_feature_margin}
\end{equation}
A larger $M_{\mathrm{feat}}$ indicates stronger relative feature support for the ground-truth class over the current TopWrong class. Unlike conventional inter-class distances computed independently of the prediction state, this metric explicitly evaluates the feature-space separation associated with the dominant point-wise competitor. We report $M_{\mathrm{feat}}$ as \emph{Feat. Margin}.

\paragraph{Expected calibration error (ECE).}
We additionally measure the calibration of the output distribution using Expected Calibration Error. For each point, let
\begin{equation}
\hat{y}*i
=
\underset{c}{\operatorname{argmax}};p*{i,c},
\qquad
q_i
=
\underset{c}{\max};p_{i,c}
\end{equation}
denote the predicted label and its confidence, respectively. We partition the confidence interval $[0,1]$ into $B$ disjoint bins ${\mathcal{B}*b}*{b=1}^{B}$. For each bin, prediction accuracy and mean confidence are computed as
\begin{equation}
\operatorname{acc}(\mathcal{B}_b)
=
\frac{1}{|\mathcal{B}*b|}
\sum*{i\in\mathcal{B}*b}
\1*{{\hat{y}_i=y_i}},
\end{equation}
and
\begin{equation}
\operatorname{conf}(\mathcal{B}_b)
=
\frac{1}{|\mathcal{B}*b|}
\sum*{i\in\mathcal{B}*b}
q_i .
\end{equation}
ECE is defined as
\begin{equation}
\operatorname{ECE}
=
\sum*{b=1}^{B}
\frac{|\mathcal{B}_b|}{N}
\left|
\operatorname{acc}(\mathcal{B}_b)
-
\operatorname{conf}(\mathcal{B}_b)
\right|.
\label{eq:diagnostic_ece}
\end{equation}
A lower ECE indicates better agreement between prediction confidence and empirical correctness. The same binning protocol is used for all compared methods.

\paragraph{TopWrong suppression (TopWrong Supp.).}
To quantify how strongly a regularizer suppresses the dominant incorrect prediction, we first compute the average TopWrong confidence of model $\mathcal{M}$:
\begin{equation}
T(\mathcal{M})
=
\frac{1}{N}
\sum_{i=1}^{N}
\max_{c\neq y_i}
p_{i,c}^{\mathcal{M}} .
\label{eq:topwrong_confidence}
\end{equation}
Let $\mathcal{M}*{0}$ denote the corresponding unregularized VOLT-S baseline and $\mathcal{M}$ denote a model trained with an additional regularization objective. We define TopWrong suppression relative to the baseline as
\begin{equation}
S*{\mathrm{TW}}(\mathcal{M})
=
T(\mathcal{M}*{0})
-
T(\mathcal{M}).
\label{eq:topwrong_suppression}
\end{equation}
Accordingly,
\begin{equation}
S*{\mathrm{TW}}(\mathcal{M}_{0})=0.
\end{equation}
A positive value indicates that the regularized model decreases the average confidence of its strongest incorrect prediction relative to the baseline, whereas a negative value indicates an increase. This baseline-relative definition explains the zero TopWrong Supp. value reported for VOLT-S in Table~\ref{tab:motivation_dual_dataset}.

\paragraph{Computation protocol.}
All diagnostic metrics are computed after training with the model in evaluation mode. For each compared method, we extract the pre-head features and output probabilities from exactly the same validation samples. Class prototypes and feature-space metrics are computed independently for each trained model, whereas TopWrong Supp. is measured relative to the corresponding unregularized VOLT-S baseline. No diagnostic metric is used for model selection or directly optimized during training. Therefore, Table~\ref{tab:motivation_dual_dataset} is intended to analyze the relationship between surrogate properties and downstream segmentation accuracy rather than to define additional training objectives.

The four diagnostics capture complementary properties:
Intra-Comp. measures intra-class feature concentration, Feat. Margin measures prediction-state-dependent feature separation between the G.T. and TopWrong classes, ECE measures output calibration, and TopWrong Supp. measures the reduction of dominant incorrect confidence relative to the baseline. Their disagreement with mIoU in Table~\ref{tab:motivation_dual_dataset} therefore indicates that improving an individual feature- or output-space proxy does not necessarily translate into improved point-level semantic segmentation.

\subsection{Point-level competition diagnostics on ScanNetV2 and ScanNet++}
Table~\ref{tab:regularizer_comparison} reports the aggregate segmentation performance of conventional regularizers relative to the VOLT-S baseline. To examine the corresponding changes in individual predictions, we provide bucket-wise competition diagnostics on ScanNetV2 and ScanNet++ in Tables~\ref{tab:full_bucket_diagnostics_scannet} and \ref{tab:full_bucket_diagnostics_scannetpp}, respectively. Points are grouped according to their baseline G.T.--TopWrong probability margins, and these bucket assignments are retained across the evaluated methods. The diagnostics compare baseline and fine-tuned predictions: correction records transitions from initially incorrect to correct predictions, while degradation records transitions from initially correct to incorrect predictions. Within each margin bucket, both transition rates are normalized by the number of points in that bucket, whereas the overall rates are normalized by the total number of evaluated points. Net change is computed as correction minus degradation under the corresponding normalization; the overall net change therefore equals the change in overall point accuracy on the same evaluation set. We additionally report changes in G.T. confidence, TopWrong probability suppression, and the G.T.--TopWrong margin relative to the baseline to characterize local class competition alongside prediction transitions. Transition rates are reported as percentages, while probability differences, margin differences, and net accuracy changes are expressed in percentage points. The \#Points column reports the number of evaluated points in each group. For compactness, ProtoCon and Conf. Penalty denote PrototypeContrastive and Confidence Penalty, respectively.

On ScanNetV2, the comparison between baseline and fine-tuned predictions shows that PointCRO achieves the highest overall net change and the lowest overall degradation among the evaluated regularizers. Although CE-Margin obtains the highest correction rate on initially misclassified points, its newly introduced errors among initially correct points outweigh its corrections, resulting in a negative overall net change. PointCRO maintains a competitive correction rate and achieves the lowest degradation rates across all initially correct margin buckets. This preservation advantage is particularly evident in the low-margin bucket, $0<m\leq0.1$, and the medium-margin bucket, $0.1<m\leq0.3$. Both groups contain correctly classified baseline points with limited G.T.–TopWrong probability separation. These endpoint results indicate that PointCRO combines correction of baseline errors with greater preservation of initially correct predictions, yielding a positive net accuracy change under the evaluated fine-tuning setting.

On ScanNet++, the endpoint prediction-transition diagnostics reveal a trend consistent with that observed on ScanNetV2. Several conventional regularizers obtain strong correction rates or favorable degradation values in individual margin buckets, but their overall net changes remain limited or negative. Such bucket-specific improvements do not necessarily translate into an overall accuracy gain, as corrections can be offset by newly introduced errors among initially correct points. Among the evaluated methods, PointCRO achieves the highest overall net change and the lowest overall degradation. Its advantage in preserving correct predictions is particularly evident in the medium-margin bucket, $0.1<m\leq0.3$, where it exhibits the lowest degradation rate. These points are correctly classified by the baseline but have a smaller G.T.–TopWrong probability margin than points in the high-margin bucket. These endpoint observations support a favorable balance between error correction and preservation of initially correct predictions on ScanNet++ under the evaluated protocol, complementing the corresponding findings on ScanNetV2.

\begin{table}[t]
\centering
\caption{
Full point-level competition diagnostics across margin buckets on ScanNetV2.
Bucket-wise correction and degradation rates are normalized within each bucket, whereas the overall rates are normalized by the total number of evaluated points.
Except for \#Points, all values are reported in percentage.
}
\label{tab:full_bucket_diagnostics_scannet}
\scriptsize
\setlength{\tabcolsep}{2.6pt}
\renewcommand{\arraystretch}{0.88}
\resizebox{\linewidth}{!}{
\begin{tabular}{llrrrrrrr}
\toprule
Method 
& Bucket 
& \#Points 
& $\Delta p_{\mathrm{G.T.}}$ $\uparrow$
& TW Supp. $\uparrow$
& $\Delta$Margin $\uparrow$
& Corr. $\uparrow$
& Deg. $\downarrow$
& Net $\uparrow$ \\
\midrule

Base. 
& All & 35,881,054 & 0.00 & 0.00 & 0.00 & 0.00 & 0.00 & 0.00 \\

\midrule
+ TripletMargin 
& $m \leq 0$ & 2,953,945 & 8.48 & 10.77 & 19.24 & 18.45 & 0.00 & 18.45 \\
& $0 < m \leq 0.1$ & 212,537 & 4.36 & 3.41 & 7.77 & 0.00 & 41.64 & -41.64 \\
& $0.1 < m \leq 0.3$ & 467,421 & 2.79 & 1.77 & 4.56 & 0.00 & 28.93 & -28.93 \\
& $m > 0.3$ & 32,247,151 & -1.10 & -0.73 & -1.83 & 0.00 & 0.83 & -0.83 \\
& Overall & 35,881,054 & -0.23 & 0.27 & 0.04 & 1.52 & 1.37 & 0.15 \\

\midrule
+ SupCon 
& $m \leq 0$ & 2,953,945 & 8.76 & 10.19 & 18.95 & 18.52 & 0.00 & 18.52 \\
& $0 < m \leq 0.1$ & 212,537 & 5.22 & 3.93 & 9.15 & 0.00 & 40.38 & -40.38 \\
& $0.1 < m \leq 0.3$ & 467,421 & 3.75 & 2.38 & 6.13 & 0.00 & 26.95 & -26.95 \\
& $m > 0.3$ & 32,247,151 & -0.84 & -0.72 & -1.55 & 0.00 & 0.93 & -0.93 \\
& Overall & 35,881,054 & 0.05 & 0.25 & 0.30 & 1.52 & 1.43 & 0.10 \\

\midrule
+ ProtoCon 
& $m \leq 0$ & 2,953,945 & 6.70 & 9.93 & 16.63 & 16.78 & 0.00 & 16.78 \\
& $0 < m \leq 0.1$ & 212,537 & 3.20 & 4.71 & 7.91 & 0.00 & 41.95 & -41.95 \\
& $0.1 < m \leq 0.3$ & 467,421 & 2.50 & 3.76 & 6.26 & 0.00 & 27.61 & -27.61 \\
& $m > 0.3$ & 32,247,151 & -1.28 & -0.64 & -1.91 & 0.00 & 0.82 & -0.82 \\
& Overall & 35,881,054 & -0.55 & 0.32 & -0.22 & 1.38 & 1.34 & 0.04 \\

\midrule
+ ProbL2 
& $m \leq 0$ & 2,953,945 & 9.31 & 11.59 & 20.90 & 19.44 & 0.00 & 19.44 \\
& $0 < m \leq 0.1$ & 212,537 & 4.32 & 4.06 & 8.38 & 0.00 & 41.06 & -41.06 \\
& $0.1 < m \leq 0.3$ & 467,421 & 2.84 & 2.42 & 5.26 & 0.00 & 27.24 & -27.24 \\
& $m > 0.3$ & 32,247,151 & -2.20 & -0.91 & -3.11 & 0.00 & 1.02 & -1.02 \\
& Overall & 35,881,054 & -1.15 & 0.19 & -0.96 & 1.60 & 1.52 & 0.08 \\

\midrule
+ EntropyMin 
& $m \leq 0$ & 2,953,945 & 7.84 & 2.52 & 10.36 & 17.25 & 0.00 & 17.25 \\
& $0 < m \leq 0.1$ & 212,537 & 8.80 & -0.60 & 8.21 & 0.00 & 44.00 & -44.00 \\
& $0.1 < m \leq 0.3$ & 467,421 & 9.73 & 0.14 & 9.88 & 0.00 & 30.27 & -30.27 \\
& $m > 0.3$ & 32,247,151 & 5.53 & 0.14 & 5.67 & 0.00 & 0.98 & -0.98 \\
& Overall & 35,881,054 & 5.80 & 0.33 & 6.12 & 1.42 & 1.54 & -0.12 \\

\midrule
+ Conf. Penalty 
& $m \leq 0$ & 2,953,945 & -1.75 & 51.87 & 50.12 & 19.49 & 0.00 & 19.49 \\
& $0 < m \leq 0.1$ & 212,537 & -26.56 & 24.70 & -1.86 & 0.00 & 41.69 & -41.69 \\
& $0.1 < m \leq 0.3$ & 467,421 & -33.17 & 19.18 & -14.00 & 0.00 & 29.00 & -29.00 \\
& $m > 0.3$ & 32,247,151 & -62.65 & -2.89 & -65.54 & 0.00 & 0.99 & -0.99 \\
& Overall & 35,881,054 & -57.04 & 2.07 & -54.97 & 1.60 & 1.52 & 0.09 \\

\midrule
+ CenterLoss 
& $m \leq 0$ & 2,953,945 & 7.07 & 9.15 & 16.22 & 16.81 & 0.00 & 16.81 \\
& $0 < m \leq 0.1$ & 212,537 & 4.55 & 3.67 & 8.22 & 0.00 & 41.62 & -41.62 \\
& $0.1 < m \leq 0.3$ & 467,421 & 2.95 & 2.12 & 5.07 & 0.00 & 27.93 & -27.93 \\
& $m > 0.3$ & 32,247,151 & -1.08 & -0.78 & -1.86 & 0.00 & 0.95 & -0.95 \\
& Overall & 35,881,054 & -0.33 & 0.10 & -0.23 & 1.38 & 1.47 & -0.08 \\

\midrule
+ CE-Margin 
& $m \leq 0$ & 2,953,945 & 11.28 & 11.75 & 23.03 & \textbf{20.61} & 0.00 & \textbf{20.61} \\
& $0 < m \leq 0.1$ & 212,537 & 5.19 & 2.12 & 7.31 & 0.00 & 41.05 & -41.05 \\
& $0.1 < m \leq 0.3$ & 467,421 & 2.69 & -0.38 & 2.31 & 0.00 & 30.97 & -30.97 \\
& $m > 0.3$ & 32,247,151 & 0.67 & -1.26 & -0.58 & 0.00 & 1.22 & -1.22 \\
& Overall & 35,881,054 & 1.60 & -0.15 & 1.44 & \textbf{1.70} & 1.74 & -0.04 \\

\midrule
+ PointCRO 
& $m \leq 0$ & 2,953,945 & 8.20 & 9.44 & 17.64 & 18.77 & 0.00 & 18.77 \\
& $0 < m \leq 0.1$ & 212,537 & 6.27 & 4.47 & 10.74 & 0.00 & \textbf{38.52} & \textbf{-38.52} \\
& $0.1 < m \leq 0.3$ & 467,421 & 5.95 & 3.90 & 9.86 & 0.00 & \textbf{23.95} & \textbf{-23.95} \\
& $m > 0.3$ & 32,247,151 & -0.31 & -0.36 & -0.67 & 0.00 & \textbf{0.59} & \textbf{-0.59} \\
& Overall & 35,881,054 & 0.52 & 0.53 & 1.04 & 1.55 & \textbf{1.07} & \textbf{0.48} \\

\bottomrule
\end{tabular}
}
\end{table}

\begin{table}[t]
\centering
\caption{
Full point-level competition diagnostics across margin buckets on ScanNet++.
Bucket-wise correction and degradation rates are normalized within each bucket, whereas the overall rates are normalized by the total number of evaluated points.
Except for \#Points, all values are reported in percentage.
}
\label{tab:full_bucket_diagnostics_scannetpp}
\scriptsize
\setlength{\tabcolsep}{2.6pt}
\renewcommand{\arraystretch}{0.88}
\resizebox{\linewidth}{!}{
\begin{tabular}{llrrrrrrr}
\toprule
Method 
& Bucket 
& \#Points 
& $\Delta p_{\mathrm{G.T.}}$ $\uparrow$
& TW Supp. $\uparrow$
& $\Delta$Margin $\uparrow$
& Corr. $\uparrow$
& Deg. $\downarrow$
& Net $\uparrow$ \\
\midrule

Base. 
& All & 55,704,463 & 0.00 & 0.00 & 0.00 & 0.00 & 0.00 & 0.00 \\

\midrule
+ TripletMargin 
& $m \leq 0$ & 6,554,370 & 4.83 & 6.16 & 10.98 & \textbf{15.30} & 0.00 & \textbf{15.30} \\
& $0 < m \leq 0.1$ & 460,479 & 2.39 & 2.29 & 4.68 & 0.00 & \textbf{42.81} & \textbf{-42.81} \\
& $0.1 < m \leq 0.3$ & 973,255 & -0.88 & -0.56 & -1.44 & 0.00 & 32.69 & -32.69 \\
& $m > 0.3$ & 47,716,359 & -0.45 & -0.80 & -1.25 & 0.00 & 1.15 & -1.15 \\
& Overall & 55,704,463 & 0.19 & 0.04 & 0.24 & \textbf{1.80} & 1.91 & -0.11 \\

\midrule
+ SupCon 
& $m \leq 0$ & 6,554,370 & 3.74 & 5.77 & 9.51 & 14.22 & 0.00 & 14.22 \\
& $0 < m \leq 0.1$ & 460,479 & 0.44 & 1.50 & 1.95 & 0.00 & 43.78 & -43.78 \\
& $0.1 < m \leq 0.3$ & 973,255 & -0.22 & 0.86 & 0.64 & 0.00 & 28.71 & -28.71 \\
& $m > 0.3$ & 47,716,359 & -0.28 & -0.46 & -0.74 & 0.00 & 0.91 & -0.91 \\
& Overall & 55,704,463 & 0.20 & 0.31 & 0.51 & 1.67 & 1.65 & 0.03 \\

\midrule
+ ProtoCon 
& $m \leq 0$ & 6,554,370 & 3.62 & 6.46 & 10.08 & 13.28 & 0.00 & 13.28 \\
& $0 < m \leq 0.1$ & 460,479 & -0.48 & 2.29 & 1.81 & 0.00 & 46.69 & -46.69 \\
& $0.1 < m \leq 0.3$ & 973,255 & -0.50 & 1.95 & 1.45 & 0.00 & 29.48 & -29.48 \\
& $m > 0.3$ & 47,716,359 & -0.68 & -0.39 & -1.06 & 0.00 & \textbf{0.79} & \textbf{-0.79} \\
& Overall & 55,704,463 & -0.17 & 0.48 & 0.32 & 1.56 & 1.57 & -0.01 \\

\midrule
+ ProbL2 
& $m \leq 0$ & 6,554,370 & 3.27 & 5.53 & 8.80 & 12.95 & 0.00 & 12.95 \\
& $0 < m \leq 0.1$ & 460,479 & 0.97 & 1.40 & 2.37 & 0.00 & 45.20 & -45.20 \\
& $0.1 < m \leq 0.3$ & 973,255 & -0.40 & 0.09 & -0.31 & 0.00 & 31.45 & -31.45 \\
& $m > 0.3$ & 47,716,359 & -0.91 & -0.59 & -1.50 & 0.00 & 1.11 & -1.11 \\
& Overall & 55,704,463 & -0.39 & 0.16 & -0.23 & 1.52 & 1.88 & -0.35 \\

\midrule
+ EntropyMin 
& $m \leq 0$ & 6,554,370 & 4.61 & -2.38 & 2.23 & 14.82 & 0.00 & 14.82 \\
& $0 < m \leq 0.1$ & 460,479 & 7.78 & -3.00 & 4.78 & 0.00 & 44.86 & -44.86 \\
& $0.1 < m \leq 0.3$ & 973,255 & 8.02 & -2.19 & 5.83 & 0.00 & 31.75 & -31.75 \\
& $m > 0.3$ & 47,716,359 & 6.89 & -0.08 & 6.81 & 0.00 & 1.44 & -1.44 \\
& Overall & 55,704,463 & 6.65 & -0.42 & 6.24 & 1.74 & 2.16 & -0.41 \\

\midrule
+ Conf. Penalty 
& $m \leq 0$ & 6,554,370 & -2.22 & 35.53 & 33.31 & 13.95 & 0.00 & 13.95 \\
& $0 < m \leq 0.1$ & 460,479 & -18.56 & 16.50 & -2.06 & 0.00 & 45.64 & -45.64 \\
& $0.1 < m \leq 0.3$ & 973,255 & -24.03 & 12.36 & -11.67 & 0.00 & 34.45 & -34.45 \\
& $m > 0.3$ & 47,716,359 & -38.31 & -0.49 & -38.80 & 0.00 & 1.25 & -1.25 \\
& Overall & 55,704,463 & -33.65 & 4.11 & -29.54 & 1.64 & 2.05 & -0.41 \\

\midrule
+ CenterLoss 
& $m \leq 0$ & 6,554,370 & 3.51 & 6.58 & 10.09 & 13.66 & 0.00 & 13.66 \\
& $0 < m \leq 0.1$ & 460,479 & -0.24 & 2.10 & 1.86 & 0.00 & 47.17 & -47.17 \\
& $0.1 < m \leq 0.3$ & 973,255 & -2.30 & 0.48 & -1.82 & 0.00 & 31.97 & -31.97 \\
& $m > 0.3$ & 47,716,359 & -0.52 & -0.62 & -1.14 & 0.00 & 0.98 & -0.98 \\
& Overall & 55,704,463 & -0.08 & 0.27 & 0.19 & 1.61 & 1.79 & -0.18 \\

\midrule
+ CE-Margin 
& $m \leq 0$ & 6,554,370 & 5.17 & 2.90 & 8.07 & 13.73 & 0.00 & 13.73 \\
& $0 < m \leq 0.1$ & 460,479 & 3.60 & -0.84 & 2.75 & 0.00 & 45.95 & -45.95 \\
& $0.1 < m \leq 0.3$ & 973,255 & 2.08 & -2.00 & 0.08 & 0.00 & 33.58 & -33.58 \\
& $m > 0.3$ & 47,716,359 & 3.69 & -0.87 & 2.82 & 0.00 & 1.25 & -1.25 \\
& Overall & 55,704,463 & 3.84 & -0.45 & 3.39 & 1.62 & 2.04 & -0.42 \\

\midrule
+ PointCRO 
& $m \leq 0$ & 6,554,370 & 4.22 & 4.70 & 8.92 & 13.53 & 0.00 & 13.53 \\
& $0 < m \leq 0.1$ & 460,479 & 2.08 & 0.34 & 2.41 & 0.00 & 43.01 & -43.01 \\
& $0.1 < m \leq 0.3$ & 973,255 & 1.38 & -0.38 & 1.00 & 0.00 & \textbf{26.99} & \textbf{-26.99} \\
& $m > 0.3$ & 47,716,359 & 0.45 & -0.58 & -0.13 & 0.00 & 0.81 & -0.81 \\
& Overall & 55,704,463 & 0.92 & 0.05 & 0.98 & 1.59 & \textbf{1.52} & \textbf{0.07} \\

\bottomrule
\end{tabular}
}
\end{table}

\begin{table}[t]
\centering
\caption{
Comparison with conventional distribution-level and feature-level regularization methods on ScanNetV2 and ScanNet++.
All methods are applied on top of the same VOLT-S baseline.
}
\label{tab:regularizer_comparison}
\setlength{\tabcolsep}{3pt}
\begin{tabular}{lcccc}
\toprule
\multirow{2}{*}{Method} 
& \multicolumn{2}{c}{ScanNetV2} 
& \multicolumn{2}{c}{ScanNet++} \\
\cmidrule(lr){2-3} \cmidrule(lr){4-5}
& mIoU (\%) $\uparrow$ & OA (\%) $\uparrow$
& mIoU (\%) $\uparrow$ & OA (\%) $\uparrow$ \\
\midrule
VOLT-S Baseline 
& 77.3 & 91.8
& 50.2 & 88.2 \\

\midrule
+ EntropyMin 
& 77.3 & 91.6
& \underline{50.9} & 87.9 \\

+ Conf. Penalty 
& 77.6 & 91.8
& 50.2 & 87.8 \\

+ ProbL2 
& 77.9 & 91.9
& 50.8 & 87.8 \\

+ CE-Margin 
& 77.4 & 91.7
& 50.2 & 87.8 \\

+ ProtoCon 
& 77.8 & 91.8
& \underline{50.9} & 88.2 \\

+ SupCon 
& 77.6 & 92.0
& 50.6 & \underline{88.3} \\

+ CenterLoss 
& 77.1 & 91.7
& 49.5 & 88.1 \\

+ TripletMargin 
& 77.8 & 91.9
& 50.2 & 88.1 \\

+ OHEM 
& 77.6 & 91.9
& 50.2 & 87.7 \\

+ Focal 
& \underline{78.0} & 92.0
& 50.7 & 87.6 \\

+ G.T.-TopWrong margin 
& 77.9 & \underline{92.1}
& 50.3 & 88.1 \\

+ Confidence Weighted Feature
& 77.9 & 91.9
& 50.4 & 87.8 \\

\midrule
+ PointCRO 
& \textbf{78.6} & \textbf{92.2}
& \textbf{51.2} & \textbf{88.3} \\
\bottomrule
\end{tabular}
\end{table}

\subsection{Analytical Comparison with Weighted CE and Margin-based Objectives}
\label{app:analytical_comparison}

This subsection clarifies how CGRO differs from point-wise loss reweighting and
margin-based supervision. The comparison is useful because all three objectives
can assign stronger updates to difficult predictions, but they do so at different
levels of granularity.

In the RWCE comparison, the baseline segmentation loss and RFKL are retained, and only the CGRO output objective is replaced. The following analysis therefore focuses on the differing output terms. Let \(w_j\) denote a detached scalar weight computed from the same reference-derived prediction-state information used by CGRO. The RWCE objective for point \(j\) is defined as
\begin{equation}
    \mathcal{L}_{\mathrm{RWCE},j}
    =
    -w_j\log p_{j,y_j},
\end{equation}
where $w_j$ is a scalar point-wise weight determined by the prediction difficulty. Its logit gradient is
\begin{equation}
    \frac{\partial \mathcal{L}_{\mathrm{RWCE},j}}
    {\partial z_{j,k}}
    =
    w_j
    \left(
        p_{j,k}
        -
        \1_{\{k=y_j\}}
    \right).
\end{equation}
Thus, RWCE incorporates prediction-state information through a scalar weight that rescales the cross-entropy logit gradient without changing its direction for each point. It retains the class competition inherent in cross-entropy, while CGRO introduces additional class-wise advantages and reference-relative probability ratios that can alter the allocation of gradients across classes.

In contrast, ignoring the probability stabilizer and the clipping boundary for
the moment, the CGRO objective for point $j$ is locally
\begin{equation}
    \widetilde{\mathcal{L}}_{\mathrm{CGRO},j}
    =
    -\frac{1}{C}
    \sum_{c\in\sC}
    A_{j,c}
    \frac{p_{j,c}}{p_{j,c}^{\mathrm{old}}}.
    \label{eq:cgro_unclipped_local}
\end{equation}
Let $\alpha_{j,c}=A_{j,c}/p_{j,c}^{\mathrm{old}}$. The corresponding logit
gradient is
\begin{equation}
    \frac{\partial \widetilde{\mathcal{L}}_{\mathrm{CGRO},j}}
    {\partial z_{j,k}}
    = -p_{j,k}\left(
        \alpha_{j,k}
        -\sum_{c\in\sC}p_{j,c}\alpha_{j,c}
    \right).
    \label{eq:cgro_gradient}
\end{equation}
The second term in Eq.~\ref{eq:cgro_gradient} couples the update of each
class to the advantages of all other classes in the same prediction group.
Consequently, CGRO assigns class-specific directions to the G.T., TopWrong,
and remaining wrong classes, rather than applying one scalar difficulty weight
to the whole point. The factor $1/p_{j,c}^{\mathrm{old}}$ also makes the update
relative to the epoch-level reference distribution.
At a reference-matching prediction \(p_j=p_j^{\mathrm{old}}\), ignoring the probability stabilizer and with clipping inactive, Eq. (22) simplifies to
$$
\frac{\partial \widetilde{\mathcal L}_{\mathrm{CGRO},j}}
{\partial z_{j,k}}
=
-A_{j,k},
$$
because \(\sum_c A_{j,c}=0\). Consequently, a gradient descent step of size \(\eta\) on the independent logits gives
$$
(z'_{j,y_j}-z'_{j,c_j^-})
-
(z_{j,y_j}-z_{j,c_j^-})
=
\eta\left(A_{j,y_j}-A_{j,c_j^-}\right)>0.
$$
This local property characterizes how the relative reward preference promotes the G.T.–TopWrong logit margin. It does not guarantee monotonic margin improvement for individual points during shared-parameter network training, where parameter coupling, additional losses, and clipping also affect the updates.
For comparison, a typical G.T.--TopWrong margin objective has the form
\begin{equation}
    \mathcal{L}_{\mathrm{margin},j}
    = \left[m_0-(z_{j,y_j}-z_{j,c_j^-})\right]_+,
    \label{eq:margin_objective}
\end{equation}
and directly modifies only the G.T./TopWrong logit difference when the margin is
violated. It does not assign separate relative advantages to the remaining wrong
classes, nor does it restrict the change relative to an epoch-level reference
distribution.

Therefore, CGRO is not equivalent to simply reweighting cross-entropy or imposing
a fixed pairwise margin. Its distinguishing elements are (i) class-wise
advantages derived from the prediction-state-aware reward, (ii) coupling among
all classes through group normalization and the softmax simplex, and (iii)
reference-relative probability-ratio clipping. The empirical comparisons with
RWCE, CE-Margin, and the ``w/o clip'' variant complement this analytical
distinction.

\subsection{Relationship to Conventional Regularization Objectives}
\label{app:relation_regularization}
For all competing regularizers, we tune their method-specific hyperparameters on the validation split using the same search budget adopted for PointCRO. The selected configurations are then fixed across the corresponding comparisons.
\paragraph{Baseline objective and comparison protocol.}
In all experiments, the baseline segmentation objective combines cross-entropy and Lovasz-Softmax losses:
\begin{equation}
    \mathcal{L}_{\mathrm{seg}}
    =
    \mathcal{L}_{\mathrm{CE}}
    +
    \lambda_{\mathrm{lovasz}}
    \mathcal{L}_{\mathrm{Lovasz}},
\label{eq:baseline_seg_loss}
\end{equation}
where $\lambda_{\mathrm{lovasz}}$ follows the corresponding baseline configuration. The same segmentation objective, initialization, training schedule, and data processing are used for the baseline, PointCRO, and all conventional regularization methods. Therefore, the reported differences are attributed to the additional regularization objective rather than to a change in the underlying segmentation loss. The complete fine-tuning objective of PointCRO is
\begin{equation}
    \mathcal{L}_{\mathrm{total}}
    =
    \mathcal{L}_{\mathrm{seg}}
    +
    \lambda_{\mathrm{cgro}}\mathcal{L}_{\mathrm{CGRO}}
    +
    \lambda_{\mathrm{rfkl}}\mathcal{L}_{\mathrm{RFKL}}.
\label{eq:app_total_loss}
\end{equation}

\paragraph{Relation to hard-example reweighting.}
Focal-style objectives and hard-example mining methods modulate point-level contributions according to prediction difficulty. The RWCE baseline additionally uses the same reference-derived prediction-state information as CGRO, but aggregates it into a scalar point-wise weight. CGRO converts this information into class-wise relative advantages and applies a reference-relative objective, allowing it to modify the allocation of updates across classes beyond scalar rescaling of the cross-entropy gradient.

\paragraph{Relation to margin-based objectives.}
Margin-based objectives generally encourage separation between the ground-truth class and one negative class through a fixed or pairwise margin. CGRO instead constructs a class competition group from the epoch-level reference prediction and jointly regulates all classes through group-relative advantages. Its correction signal depends on the ground-truth confidence, the ground-truth-versus-TopWrong margin, and the probabilities of competing incorrect classes. Furthermore, the clipped probability-ratio objective constrains changes relative to a frozen reference distribution rather than directly enforcing a fixed logit margin.

\paragraph{Relation to Lovasz-Softmax loss.}
Lovasz-Softmax is an IoU-oriented surrogate that constructs a piecewise differentiable approximation to the Jaccard loss from the sorted prediction errors. Although it may assign larger effective weights to high-impact errors, it is different from focal-style confidence reweighting, which modulates point-wise cross-entropy according to the ground-truth probability. Both objectives operate at the task-loss level and do not assign reference-derived class-wise advantages to the ground-truth, TopWrong, and other incorrect classes. CGRO is complementary to the baseline CE and Lovasz-Softmax objectives because it introduces an additional prediction-state-aware class-competition signal derived from the epoch-level reference predictions.

\paragraph{Relation to supervised feature regularization.}
Standard supervised contrastive learning assigns uniform target weights to same-class positive pairs while contrasting them against other samples. RFKL retains this contrastive structure but introduces a non-uniform intra-class reference distribution:
\begin{equation}
q_{\mathrm{norm}}(j\mid i)
\propto
\exp\!\left(
-\widetilde{d}_j
\right),
\qquad j\in\sP(i),
\end{equation}
where $\widetilde{d}_j$ is obtained by batch-wise standardization and clipping of the G.T.--TopWrong class-relative advantage gap computed from epoch-level reference predictions. The target distribution is detached from gradient computation, and same-class references with smaller scores receive larger target weights. Consequently, RFKL is gradient-equivalent to a contrastive objective with non-uniform positive weights. Its distinguishing component is the construction of these weights from reference-derived class-competition information, which guides feature-level reference weighting.

\paragraph{Coupling between output and feature spaces.}
PointCRO combines CGRO and RFKL through a shared signal derived from epoch-level reference predictions. CGRO constructs class-specific rewards from the reference prediction state and converts them into group-relative advantages for output-space optimization. RFKL uses the G.T.–TopWrong advantage gap to compute reference-weighting scores, which undergo batch-wise standardization and clipping. The resulting scores determine nonuniform weights over same-class reference points, with lower scores receiving larger weights. These weights define a detached target distribution for the feature-level KL objective, which aligns feature-induced neighbor probabilities with the reward-guided reference distribution. CGRO and RFKL remain additive terms in the overall segmentation objective, while their optimization targets share the same underlying class-competition information.

\paragraph{Empirical comparison.}
Table~\ref{tab:bucket_transition} compares PointCRO with eight representative feature- and output-space regularizers under the same VOLT-S baseline. Several conventional regularizers obtain higher correction rates on initially misclassified points, but they also cause larger degradation among initially correct points. PointCRO achieves the lowest degradation rates across the positive-margin buckets and the highest overall net change, indicating a more balanced correction behavior.

Table~\ref{tab:regularization_combinations} evaluates direct combinations of conventional feature- and output-space regularizers. Although several combinations improve the ScanNetV2 baseline, their gains are smaller or less consistent on ScanNet++. PointCRO achieves the best result on both datasets. These results show that, among the regularizers and combinations evaluated in our experiments, the improvement of PointCRO is not reproduced by simply stacking additional conventional regularization terms.

\begin{table}[t]
\centering
\caption{
Comparison with combinations of conventional feature- and output-space regularizers on ScanNetV2 and ScanNet++.
This experiment examines whether the improvement of PointCRO can be reproduced by directly stacking generic regularization terms from different spaces.
}
\label{tab:regularization_combinations}
\setlength{\tabcolsep}{3pt}
\begin{tabular}{lcccc}
\toprule
\multirow{2}{*}{Method} 
& \multicolumn{2}{c}{ScanNetV2} 
& \multicolumn{2}{c}{ScanNet++} \\
\cmidrule(lr){2-3} \cmidrule(lr){4-5}
& mIoU (\%) $\uparrow$ & OA (\%) $\uparrow$
& mIoU (\%) $\uparrow$ & OA (\%) $\uparrow$ \\
\midrule
VOLT-S Baseline 
& 77.3 & 91.8 
& 50.2 & \underline{88.2} \\

+  CE-Margin + SupCon 
& 77.5 & 91.8 
& 50.2 & 87.8 \\

+  CE-Margin + ProtoCon 
& 77.9 & 91.8 
& 49.6 & 87.9 \\

+  CE-Margin + ProbL2 
& \underline{78.2} & 92.0 
& 50.2 & 87.7 \\

+  CE-Margin + Conf. Penalty 
& 78.1 & 92.0 
& \underline{50.3} & 87.9 \\

+  CE-Margin + Conf. Penalty + SupCon 
& \underline{78.2} & \underline{92.1} 
& 50.1 & \underline{88.2} \\

+  CE-Margin + Conf. Penalty + ProtoCon 
& 77.7 & 92.0 
& 49.6 & 87.9 \\

+ Conf. Penalty + SupCon 
& 77.9 & 91.8 
& 49.6 & 87.8 \\

\midrule
+ PointCRO 
& \textbf{78.6} & \textbf{92.2} 
& \textbf{51.2} & \textbf{88.3} \\
\bottomrule
\end{tabular}
\end{table}

\subsection{Parameter-efficient fine-tuning with LoRA}
We further evaluate PointCRO in a parameter-efficient fine-tuning setting using LoRA to examine its applicability when model adaptation is restricted to a limited set of trainable parameters. Specifically, the main segmentation backbone is frozen, and only the inserted LoRA parameters are optimized. LoRA modules are introduced into the attention query, key, value, and output projection layers, with rank $r=8$, scaling factor $\alpha=16$, and dropout rate $p_{\mathrm{drop}}=0.05$. Although the original backbone parameters remain fixed, the trainable low-rank updates can modify intermediate representations and class predictions, allowing the output-space and feature-space objectives of PointCRO to guide adaptation through the inserted modules.

Using the same LoRA fine-tuning baseline, adapter placement, and trainable parameter configuration, we compare PointCRO with conventional distribution-level and feature-level regularization methods. This comparison examines the effectiveness of the proposed competition-aware optimization signal within a common, constrained adaptation setting. As reported in Table~\ref{tab:lora_regularizer_comparison}, PointCRO achieves the highest mIoU among the evaluated methods while maintaining competitive OA. These results support the compatibility of PointCRO with the evaluated LoRA configuration and suggest that its optimization objectives remain useful when parameter updates are restricted to low-rank adapters while the original backbone parameters remain fixed.

\begin{table}[t]
\centering
\caption{
Comparison with conventional regularization methods under the parameter-efficient LoRA fine-tuning setting.
The main segmentation backbone is frozen, and only the inserted LoRA parameters are trainable.
}
\label{tab:lora_regularizer_comparison}
\begin{tabular}{lcc}
\toprule
Method & mIoU $\uparrow$ & OA $\uparrow$ \\
\midrule
Baseline & 77.3 & 91.8 \\
\midrule
\quad + EntropyMin & 77.1 & 91.7 \\
\quad + Conf. Penalty & 77.2 & \textbf{91.8} \\
\quad + ProbL2 & 77.1 & 91.7 \\
\quad + CE-Margin & 77.1 & 91.7 \\
\quad + ProtoCon & 77.1 & 91.7 \\
\quad + SupCon & 77.2 & \textbf{91.8} \\
\quad + CenterLoss & 77.1 & 91.6 \\
\quad + TripletMargin & 77.1 & 91.7 \\
\midrule
\quad + PointCRO & \textbf{77.6} & \textbf{91.8} \\
\bottomrule
\end{tabular}
\end{table}

\subsection{PointCRO Implementation Details}

The PointCRO-specific hyperparameter settings for different backbones and datasets are summarized in Table~\ref{tab:pointcro_hyperparameters} and Table~\ref{tab:pointcro_outdoor_hyperparameters}. These tables specify the fine-tuning duration, the weights of the CGRO and RFKL objectives, the parameters governing reward construction and probability-ratio clipping, and the feature temperature used by RFKL. We use a largely shared set of hyperparameters across the evaluated backbones and datasets, with selected adjustments according to dataset scale or backbone characteristics. We do not perform an exhaustive hyperparameter search for every dataset–backbone combination. The corresponding settings are reported in the tables, with identical values merged only within the same backbone family. Each merged entry applies to all dataset columns that it spans.

Unless otherwise specified, all remaining configurations, including the backbone architecture, data splits, data preprocessing and augmentation, optimizer, learning-rate scheduler, and evaluation protocol, are kept identical to those of the corresponding baseline. PointCRO therefore uses the existing backbone and baseline training configuration, supplemented with its additional optimization objectives and the settings listed in the two tables. These tables document the default PointCRO configurations used for the evaluated indoor and outdoor benchmarks.

\begin{table*}[t]
\centering
\caption{
Initialization checkpoints, fine-tuning epochs, and PointCRO-specific
hyperparameter settings across indoor datasets.
The mIoU of each reproduced checkpoint is given in parentheses.
Identical settings are merged only within the same backbone family.
All unlisted configurations are inherited from the corresponding baseline. R means Reproduced.
}
\setlength{\tabcolsep}{2pt}
\label{tab:pointcro_hyperparameters}
\resizebox{\textwidth}{!}{
\begin{tabular}{lccc|cc|c|c}
\toprule
\multirow{2}{*}{Configuration}
& \multicolumn{3}{c|}{VOLT}
& \multicolumn{2}{c|}{OACNN}
& \multicolumn{1}{c|}{CamPoint}
& \multicolumn{1}{c}{PointMC} \\
\cmidrule(lr){2-4}
\cmidrule(lr){5-6}
\cmidrule(lr){7-7}
\cmidrule(lr){8-8}
& ScanNetV2
& ScanNet++
& ScanNet200
& ScanNetV2
& ScanNet++
& S3DIS
& S3DIS \\
\midrule

 Initialization checkpoint
& \multicolumn{3}{c|}{ Official}
&  R (76.1\%)
&  R (45.8\%)
&  Official
&  R (83.6\%) \\

 Fine-tuning epochs
&  80
& \multicolumn{2}{c|}{ 50}
& \multicolumn{2}{c|}{ 80}
&  30
& 30 \\

Base reward $b$
& 20
& \multicolumn{2}{c|}{50}
& 20
& 50
& 20
& 20 \\

CGRO weight $\lambda_{\mathrm{cgro}}$
& \multicolumn{3}{c|}{0.1}
& \multicolumn{2}{c|}{0.1}
& 0.1
& 0.1 \\

Margin threshold $\tau$
& \multicolumn{3}{c|}{0.30}
& \multicolumn{2}{c|}{0.30}
& 0.30
& 0.30 \\

Prediction-state-aware weight $\lambda_{\mathrm{state}}$
& \multicolumn{3}{c|}{0.50}
& \multicolumn{2}{c|}{0.50}
& 0.50
& 0.50 \\

TopWrong confidence threshold $t_{\mathrm{fp}}$
& \multicolumn{3}{c|}{0.60}
& \multicolumn{2}{c|}{0.60}
& 0.60
& 0.60 \\

Suppression strength weight $\lambda_{\mathrm{neg}}$
& \multicolumn{3}{c|}{0.50}
& \multicolumn{2}{c|}{0.50}
& 0.50
& 0.50 \\

RFKL weight $\lambda_{\mathrm{rfkl}}$
& \multicolumn{3}{c|}{1.0}
& \multicolumn{2}{c|}{1.0}
& 1.0
& 1.0 \\

Feature temperature $\tau_f$
& \multicolumn{3}{c|}{0.10}
& \multicolumn{2}{c|}{0.10}
& 0.10
& 0.10 \\

\bottomrule
\end{tabular}
}
\end{table*}

\begin{table*}[t]
\centering
\caption{
Initialization checkpoints, fine-tuning epochs, and PointCRO-specific
hyperparameter settings on outdoor point cloud datasets.
Identical settings are merged only within the same backbone family.
All unlisted configurations are inherited from the corresponding baseline.
}
\setlength{\tabcolsep}{3pt}
\label{tab:pointcro_outdoor_hyperparameters}
\begin{tabular}{lccc|cc}
\toprule
\multirow{2}{*}{Configuration}
& \multicolumn{3}{c|}{VOLT}
& \multicolumn{2}{c}{LitePT} \\
\cmidrule(lr){2-4}
\cmidrule(lr){5-6}
& Waymo
& nuScenes
& SemanticKITTI
& Waymo
& nuScenes \\
\midrule

Initialization checkpoint
& \multicolumn{3}{c|}{Official}
& \multicolumn{2}{c}{Official} \\

Fine-tuning epochs
& 25
& \multicolumn{2}{c|}{10}
& \multicolumn{2}{c}{20} \\

Base reward $b$
& 20
& \multicolumn{2}{c|}{50}
& \multicolumn{2}{c}{50} \\

CGRO weight $\lambda_{\mathrm{cgro}}$
& \multicolumn{3}{c|}{1.0}
& \multicolumn{2}{c}{1.0} \\

Margin threshold $\tau$
& \multicolumn{3}{c|}{0.20}
& \multicolumn{2}{c}{0.20} \\

Prediction-state-aware weight $\lambda_{\mathrm{state}}$
& \multicolumn{3}{c|}{0.50}
& \multicolumn{2}{c}{0.50} \\

TopWrong confidence threshold $t_{\mathrm{fp}}$
& \multicolumn{3}{c|}{0.60}
& \multicolumn{2}{c}{0.60} \\

Suppression strength weight $\lambda_{\mathrm{neg}}$
& \multicolumn{3}{c|}{1.0}
& \multicolumn{2}{c}{0.50} \\

RFKL weight $\lambda_{\mathrm{rfkl}}$
& \multicolumn{3}{c|}{1.0}
& \multicolumn{2}{c}{1.0} \\

Feature temperature $\tau_f$
& \multicolumn{3}{c|}{0.10}
& \multicolumn{2}{c}{0.10} \\

\bottomrule
\end{tabular}
\end{table*}

\subsection{Computational Analysis of RFKL}
\label{appendix:rfkl_complexity}

RFKL transfers the class-competition information modeled by CGRO
to feature relations. Given sampled point features
$\mathbf{Z}\in\mathbb{R}^{N_f\times D}$, it constructs the
temperature-scaled cosine similarity matrix
\begin{equation}
    \mathbf{S}
    =
    \frac{\widehat{\mathbf{Z}}
    \widehat{\mathbf{Z}}^{\top}}{\tau_f},
\end{equation}
where $\widehat{\mathbf{Z}}$ contains row-wise $\ell_2$-normalized
features, $N_f$ is the number of points uniformly sampled without
replacement from the current mini-batch, $D$ is the feature
dimension, and $\tau_f$ is the feature temperature.
The feature relations are aligned with a reward-guided reference
distribution that favors same-class points with lower correction
demand. Feature normalization requires $\mathcal{O}(N_fD)$
operations, while pairwise similarity computation dominates the
additional time and memory costs at $\mathcal{O}(N_f^2D)$ and
$\mathcal{O}(N_f^2)$. The main experiments use
$N_f=4096$ or $8192$ according to the dataset.

Table~\ref{tab:rfkl_profiling} profiles training and inference
on ScanNetV2 under identical hardware and implementation settings.
CGRO increases iteration time by 4.18\% over the baseline.
Adding RFKL further increases it from 374 to 460 ms while
improving mIoU from 77.9\% to 78.6\%. The complete framework
incurs a 28.1\% training overhead relative to the baseline.
Both objectives operate exclusively during training, preserving
the inference architecture, parameter count, and theoretical FLOPs.
Measured inference throughput remains similar across configurations.

\begin{table}[t]
    \centering
    \caption{
    Training cost, inference efficiency, and segmentation performance
    on ScanNetV2. Training overhead is relative to the baseline.
    }
    \label{tab:rfkl_profiling}
    \setlength{\tabcolsep}{2pt}
    \resizebox{\linewidth}{!}{
    \begin{tabular}{lccccc}
        \toprule
        Method
        & Train Time/Iter
        & Train Overhead
        & Peak Memory
        & Inference Throughput
        & mIoU \\
        & (ms/iter) $\downarrow$
        & (\%) $\downarrow$
        & (GB) $\downarrow$
        & (samples/s) $\uparrow$
        & (\%) $\uparrow$ \\
        \midrule
        Baseline
        & 359 & -- & 67.2 & 32.3 & 77.3 \\
        Baseline + CGRO
        & 374 & $+4.18$ & 68.1 & 31.7 & 77.9 \\
        PointCRO
        & 460 & $+28.1$ & 69.6 & 32.1 & \textbf{78.6} \\
        \bottomrule
    \end{tabular}
    }
\end{table}

We vary the RFKL sampling budget while fixing the architecture,
reference-weighting rule, loss coefficients, and training protocol.
As shown in Table~\ref{tab:rfkl_sampling_budget}, reducing the
budget to 2048 or 1024 points retains 78.4\% mIoU, exceeding
the CGRO control in this ablation. Total iteration time varies
only slightly across budgets, indicating that reducing the
pairwise computation yields limited savings in overall training
time under the evaluated configuration.

\begin{table}[t]
    \centering
    \caption{Effect of the RFKL sampling budget on ScanNetV2.}
    \label{tab:rfkl_sampling_budget}
    \setlength{\tabcolsep}{5pt}
    \begin{tabular}{lccc}
        \toprule
        Method
        & RFKL budget
        & mIoU (\%) $\uparrow$
        & Time (ms/iter) $\downarrow$ \\
        \midrule
        Baseline + CGRO & --   & 77.9 & 374 \\
        PointCRO        & 4096 & \textbf{78.6} & 460 \\
        PointCRO        & 2048 & 78.4 & 454 \\
        PointCRO        & 1024 & 78.4 & 455 \\
        \bottomrule
    \end{tabular}
    \label{tab:seed_consistency}
\end{table}

\subsection{Feature-Support Analysis via
\texorpdfstring{$\Delta S_{\mathrm{G.T.}}$}{Delta S G.T.} and
\texorpdfstring{$\Delta M_{\mathrm{feat}}$}{Delta M feat}}
\label{app:feature_support_analysis}

We compare feature-support changes on three fixed point sets to assess
whether the same-class support gain of PointCRO persists across shared
evaluation points. Let $\mathcal{V}$ denote the set of valid evaluation
points, $y_i$ the ground-truth label of point $i$, and $p_{i,c}^{(0)}$
the probability assigned to class $c$ by the common baseline. For each
point $i$, we define its baseline TopWrong class and probability margin as
\begin{align}
    c_i^{-,(0)}
    &=
    \underset{c\in\sC,\,c\neq y_i}{\operatorname{argmax}}
    \;p_{i,c}^{(0)}, \\
    m_i^{(0)}
    &=
    p_{i,y_i}^{(0)}-p_{i,c_i^{-,(0)}}^{(0)}.
\end{align}
For each class $c$, we select the $K=32$ points with label $c$ and
the largest baseline margins to form a set of prototypical references
$\mathcal{R}_c$. We fix the reference identities and the TopWrong class of
each query across all methods and checkpoints. To exclude self-similarity
from the ground-truth support, we use
$\mathcal{R}_{y_i}^{(-i)}=\mathcal{R}_{y_i}\setminus\{i\}$.

Let $\widehat{\vh}_i^{(s)}$ denote the $\ell_2$-normalized pre-head
feature of point $i$ at model state $s$, where $s=0$ denotes the baseline
and $s=(r,T)$ denotes the final checkpoint of method $r$. At each state,
we extract the query and reference features from the same checkpoint.
The ground-truth and baseline TopWrong feature supports are the mean
cosine similarities to the corresponding references:
\begin{align}
    S_{\mathrm{G.T.}}^{(s)}(i)
    &=
    \frac{1}{|\mathcal{R}_{y_i}^{(-i)}|}
    \sum_{j\in\mathcal{R}_{y_i}^{(-i)}}
    \left(\widehat{\vh}_i^{(s)}\right)^\top
    \widehat{\vh}_j^{(s)}, \\
    S_{\mathrm{TW}}^{(s)}(i)
    &=
    \frac{1}{|\mathcal{R}_{c_i^{-,(0)}}|}
    \sum_{j\in\mathcal{R}_{c_i^{-,(0)}}}
    \left(\widehat{\vh}_i^{(s)}\right)^\top
    \widehat{\vh}_j^{(s)}.
\end{align}
For $k\in\{\mathrm{G.T.},\mathrm{TW}\}$, the point-wise change
relative to the baseline is
\begin{equation}
    \Delta S_k^{(r)}(i)=S_k^{(r,T)}(i)-S_k^{(0)}(i).
\end{equation}
The change in the G.T.--TopWrong feature-support margin is
\begin{equation}
    \Delta M_{\mathrm{feat}}^{(r)}(i)
    =
    \Delta S_{\mathrm{G.T.}}^{(r)}(i)
    -
    \Delta S_{\mathrm{TW}}^{(r)}(i).
\end{equation}
A positive $\Delta S_{\mathrm{G.T.}}$ indicates increased similarity
to same-class references, while a positive $\Delta M_{\mathrm{feat}}$
indicates improved ground-truth support relative to TopWrong support.
The margin can improve even when both supports increase.

We construct a fixed point set for each of CGRO, CGRO + UFKL, and
PointCRO. For a method $q$, its set contains the points misclassified
by the baseline and correctly classified by the final checkpoint of $q$:
\begin{equation}
    \mathcal{C}_q
    =
    \left\{
        i\in\mathcal{V}
        \mid
        \widehat{y}_i^{(0)}\neq y_i
        \;\land\;
        \widehat{y}_i^{(q,T)}=y_i
    \right\}.
\end{equation}
We evaluate every method $r$ on all points in $\mathcal{C}_q$,
regardless of whether $r$ also corrects those points. For each
$X\in\{S_{\mathrm{G.T.}},S_{\mathrm{TW}},M_{\mathrm{feat}}\}$,
the set-level average is
\begin{equation}
    \overline{\Delta X}^{(r)}(\mathcal{C}_q)
    =
    \frac{1}{|\mathcal{C}_q|}
    \sum_{i\in\mathcal{C}_q}\Delta X^{(r)}(i).
\end{equation}
Within each set, all methods therefore share the same query points,
reference identities, and baseline TopWrong labels.
Table~\ref{tab:feature_support} in the main text reports the results
on the points corrected by CGRO, and
Table~\ref{tab:feature_support_common} reports the results on all
three fixed sets.

\begin{table}[htbp]
    \centering
    \caption{Average feature-support changes relative to the common
    baseline on three fixed corrected-point sets. Bold indicates
    the largest ground-truth support gain and feature-support margin
    gain within each set.}
    \label{tab:feature_support_common}
    \begin{tabular}{@{}llrrr@{}}
        \toprule
        Fixed point set & Evaluated method
        & $\Delta S_{\mathrm{G.T.}}$
        & $\Delta S_{\mathrm{TW}}$
        & $\Delta M_{\mathrm{feat}}$ \\
        \midrule
        Corrected by CGRO & CGRO
        & $+0.058963$ & $-0.089326$ & $+0.148289$ \\
        (623,013 points) & CGRO + UFKL
        & $-0.001680$ & $-0.179472$ & $+0.177792$ \\
        & PointCRO
        & $\mathbf{+0.333579}$ & $+0.150770$ & $\mathbf{+0.182809}$ \\
        \midrule
        Corrected by CGRO + UFKL & CGRO
        & $+0.044097$ & $-0.077834$ & $+0.121931$ \\
        (647,763 points) & CGRO + UFKL
        & $+0.030939$ & $-0.209985$ & $\mathbf{+0.240924}$ \\
        & PointCRO
        & $\mathbf{+0.331329}$ & $+0.153773$ & $+0.177556$ \\
        \midrule
        Corrected by PointCRO & CGRO
        & $+0.040201$ & $-0.076494$ & $+0.116695$ \\
        (681,137 points) & CGRO + UFKL
        & $-0.007194$ & $-0.183610$ & $+0.176417$ \\
        & PointCRO
        & $\mathbf{+0.366003}$ & $+0.119659$ & $\mathbf{+0.246343}$ \\
        \bottomrule
    \end{tabular}
\end{table}

PointCRO yields the largest increase in same-class similarity on
all three fixed sets, including both sets defined by the comparison
methods. Its feature-support margin improves on every set because
the increase in ground-truth support exceeds the increase in TopWrong
support. PointCRO achieves the largest margin gain on the CGRO and
PointCRO sets. The consistent same-class support gain across
shared point sets is consistent with the intended transfer of
class-competition signals from the output space to the feature space.

\subsection{Hyperparameter Sensitivity Analysis}
\label{app:hyperparameter_sensitivity}

\begin{table}[t]
\centering
\caption{
Joint sensitivity analysis of $\lambda_{\mathrm{CGRO}}$ and
$\lambda_{\mathrm{RFKL}}$ on ScanNetV2.
Each entry reports the mIoU (\%) obtained with the corresponding combination
of CGRO and RFKL loss weights.
}
\label{tab:weight_sensitivity}
\begin{tabular}{c|cccc}
\toprule
\multirow{2}{*}{$\lambda_{\mathrm{CGRO}}$}
& \multicolumn{4}{c}{$\lambda_{\mathrm{RFKL}}$} \\
\cmidrule(lr){2-5}
& 0.25 & 0.5 & 1.0 & 2.0 \\
\midrule
0.025 & 78.3 & 78.5 & 78.1 & 78.2 \\
0.05  & 78.0 & 78.2 & 78.5 & 78.2 \\
0.10  & 78.0 & 77.7 & 78.6 & 78.1 \\
0.20  & 78.1 & 77.9 & 78.3 & 77.8 \\
\bottomrule
\end{tabular}
\end{table}

We further investigate the sensitivity of PointCRO to its key hyperparameters, focusing on the weighting of its optimization objectives and the construction of class-wise rewards. First, we examine the loss weights of the two main components, $\lambda_{\mathrm{CGRO}}$ and $\lambda_{\mathrm{RFKL}}$, which control the contributions of output-space class competition optimization and feature-space reward-guided regularization to the overall fine-tuning objective. Specifically, we vary $\lambda_{\mathrm{CGRO}}$ over ${0.025, 0.05, 0.1, 0.2}$ and $\lambda_{\mathrm{RFKL}}$ over ${0.25, 0.5, 1.0, 2.0}$, while keeping all other training configurations unchanged. Evaluating all $4\times4$ combinations allows us to characterize their joint sensitivity and assess how different balances between the two auxiliary objectives affect segmentation performance under the evaluated fine-tuning configuration. The results are reported in Table~\ref{tab:weight_sensitivity}.

We additionally analyze the sensitivity to the base G.T. reward scale $b$ in CGRO, which scales the positive reward assigned to the ground-truth class before group-relative normalization. By adjusting the positive reward relative to the incorrect-class rewards, $b$ influences the reward configuration from which class-wise advantages are derived. We vary $b$ over ${1, 5, 20, 50, 100}$ while fixing the remaining hyperparameters to their default settings. This analysis examines how segmentation performance changes across the tested reward scales and whether the effectiveness of PointCRO depends strongly on a particular choice of $b$. The results are reported in Table~\ref{tab:b_sensitivity}.

\begin{table}[t]
\centering
\caption{
Sensitivity analysis of the Base reward scale $b$ in CGRO on ScanNetV2.
All other hyperparameters are fixed to their default settings.
}
\label{tab:b_sensitivity}
\begin{tabular}{c|ccccc}
\toprule
$b$ & 1 & 5 & 20 & 50 & 100 \\
\midrule
mIoU (\%) & 78.3 & 78.2 & 78.6 & 78.3 & 78.2 \\
\bottomrule
\end{tabular}
\end{table}

\subsection{Class-wise Analysis on ScanNetV2}
\label{sec:classwise_analysis_scannet}

To better understand how PointCRO affects different semantic classes, we provide a class-wise analysis on the ScanNet validation set in Tables~\ref{tab:scannet_classwise_iou}, and~\ref{tab:scannet_degraded_classes}.
The results show that PointCRO improves the overall segmentation performance and brings gains to most semantic classes.
This indicates that the proposed objective does not merely benefit a small subset of categories, but provides a broadly effective optimization signal for point-level semantic segmentation.
A closer inspection shows that the improved categories are mainly object classes that are prone to local ambiguity or inter-class confusion, such as furniture-related and small indoor objects.
These categories often share similar geometric structures or appear in spatially related contexts, making the separation between the ground-truth class and plausible incorrect classes more difficult.
This behavior is consistent with the design of PointCRO, which explicitly models the local competition between the ground-truth class and the most competitive wrong class.
By assigning prediction-state-aware optimization signals, PointCRO can better guide ambiguous points toward their correct semantic classes.

For the few categories with decreased IoU, Table~\ref{tab:scannet_degraded_classes} further compares the corresponding class accuracy changes.
For several degraded categories, class accuracy is maintained or slightly improved while IoU decreases.
This suggests that the performance drop is not necessarily caused by a reduced ability to recognize ground-truth points of these classes.
Instead, it may be related to increased false-positive predictions from other categories, which affects precision and consequently reduces IoU.
For categories where both IoU and class accuracy decrease, the degradation may involve both missed ground-truth points and increased confusion with neighboring or semantically related classes.
Overall, the class-wise analysis suggests that PointCRO mainly improves categories with stronger prediction ambiguity, while causing only limited degradation on a small number of classes.
This is aligned with the goal of prediction-state-aware class competition modeling
\begin{table*}[t]
\centering
\caption{
Class-wise IoU comparison on the ScanNet validation set.
The better result between the baseline and PointCRO is highlighted in bold.
}
\label{tab:scannet_classwise_iou}
\setlength{\tabcolsep}{5pt}
\begin{tabular}{lccc|lccc}
\toprule
Class
& Baseline & PointCRO & $\Delta$IoU
& Class
& Baseline & PointCRO & $\Delta$IoU \\
\midrule
Wall
& 87.37 & \textbf{88.01}
& +0.64
& Picture
& 34.78 & \textbf{38.90}
& +4.12 \\

Floor
& \textbf{95.49} & 95.44
& -0.05
& Counter
& 69.57 & \textbf{72.31}
& +2.74 \\

Cabinet
& 74.64 & \textbf{77.25}
& +2.61
& Desk
& 72.90 & \textbf{75.82}
& +2.92 \\

Bed
& \textbf{85.04} & 84.09
& -0.95
& Curtain
& 82.81 & \textbf{83.35}
& +0.54 \\

Chair
& \textbf{92.40} & 92.18
& -0.22
& Refrigerator
& 71.34 & \textbf{75.35}
& +4.01 \\

Sofa
& 83.06 & \textbf{83.81}
& +0.75
& Shower curtain
& 77.98 & \textbf{78.50}
& +0.52 \\

Table
& 76.42 & \textbf{79.61}
& +3.19
& Toilet
& \textbf{95.57} & 93.81
& -1.76 \\

Door
& 67.87 & \textbf{68.24}
& +0.37
& Sink
& 71.70 & \textbf{72.28}
& +0.58 \\

Window
& 71.34 & \textbf{72.93}
& +1.59
& Bathtub
& 87.92 & \textbf{89.32}
& +1.40 \\

Bookshelf
& 84.43 & \textbf{84.82}
& +0.39
& Other furniture
& 62.83 & \textbf{66.13}
& +3.30 \\
\bottomrule
\end{tabular}
\end{table*}

\begin{table}[t]
\centering
\caption{
Detailed analysis of categories with decreased IoU on the ScanNet validation set.
$\Delta$IoU and $\Delta$Acc denote the changes from the baseline to PointCRO, measured in percentage points.
}
\label{tab:scannet_degraded_classes}
\begin{tabular}{lcccccc}
\toprule
Class
& \multicolumn{2}{c}{IoU}
& $\Delta$IoU
& \multicolumn{2}{c}{Class Acc.}
& $\Delta$Acc \\
\cmidrule(lr){2-3}
\cmidrule(lr){5-6}
& Base & PointCRO & & Base & PointCRO & \\
\midrule
Floor
& 95.49 & 95.44 & -0.05
& 98.24 & 98.30 & +0.06 \\

Bed
& 85.04 & 84.09 & -0.95
& 90.86 & 90.54 & -0.32 \\

Chair
& 92.40 & 92.18 & -0.22
& 95.20 & 95.52 & +0.32 \\

Toilet
& 95.57 & 93.81 & -1.76
& 97.92 & 97.98 & +0.06 \\
\bottomrule
\end{tabular}
\end{table}

\subsection{Comparison with a Simpler Output Objective}
\label{sec:simpler_output_objective}

To assess whether the CGRO formulation provides benefits beyond the availability of class-competition information, we replace its probability-ratio and clipping surrogate with a simpler signed advantage-weighted log-probability objective. This control retains the original reward construction, complete class-wise advantages, class-expectation measure, and RFKL configuration.
Let $p_{\theta,i,c}$ and $\bar{p}_{i,c}$ denote the current prediction and detached old-policy prediction, respectively, and let $A_{i,c}$ denote the original group-relative advantage. We preserve the mixed class-expectation measure:
\begin{equation}
\mu_{i,c}
=
\frac{1}{2}\bar{p}_{i,c}
+
\frac{1}{2}\mathbf{1}[c=y_i].
\label{eq:control_expectation}
\end{equation}
The simpler objective is defined as
\begin{equation}
\mathcal{L}_{\mathrm{ALP}}
=
-\frac{1}{|\mathcal{V}|}
\sum_{i\in\mathcal{V}}
\sum_{c=1}^{C}
\mu_{i,c}
\operatorname{sg}(A_{i,c})
\log p_{\theta,i,c},
\label{eq:control_alp}
\end{equation}
where $\mathcal{V}$ is the set of valid labeled points and
$\operatorname{sg}(\cdot)$ denotes stop-gradient. Unlike scalar cross-entropy reweighting, this objective preserves the signed advantages of all classes, including incorrect classes. It removes the reference probability ratio and clipping surrogate while leaving the competition signals unchanged in their construction.

The total training objective remains
\begin{equation}
\mathcal{L}
=
\mathcal{L}_{\mathrm{base}}
+
\lambda_{\mathrm{out}}\mathcal{L}_{\mathrm{out}}
+
\lambda_{\mathrm{feat}}\mathcal{L}_{\mathrm{feat}},
\label{eq:control_training_objective}
\end{equation}
where $\mathcal{L}_{\mathrm{base}}$ includes the baseline supervised and distillation objectives. We replace only
$\mathcal{L}_{\mathrm{out}}$ with $\mathcal{L}_{\mathrm{ALP}}$, retaining
$\lambda_{\mathrm{out}}=0.01$ and
$\lambda_{\mathrm{feat}}=1$ without separately tuning the alternative objective.

The control inherits the saved training configuration of the historical full-method experiment, including initialization, optimizer, learning-rate schedule, augmentation, and evaluation procedure. The full old policy is synchronized after each optimizer step. All results are obtained by precise evaluation on the ScanNet validation set. As shown in Table~\ref{tab:simpler_output_objective}, CGRO outperforms the simpler objective by 0.4\%. Since the alternative retains the complete class-wise advantages and their expectation measure, this result supports an incremental benefit from the probability-ratio and clipping formulation under the evaluated configuration.

\begin{table}[t]
\centering
\caption{Output-objective comparison on the ScanNet validation set.Both variants retain the original RFKL configuration.}
\label{tab:simpler_output_objective}
\begin{tabular}{lc}
\toprule
Output objective & mIoU (\%) \\
\midrule
Advantage-weighted log probability & 78.2 \\
CGRO & \textbf{78.6} \\
\bottomrule
\end{tabular}
\end{table}

\subsection{Comparison of Reference-Weighting Rules}
\label{sec:reference_weighting_comparison}

We further assess whether the advantage-derived reference weights provide benefits over simpler confidence- and margin-based rules. All variants retain CGRO and the same feature-loss configuration, changing only the positive-reference weighting rule. In particular, the original advantage-derived anchor weights remain unchanged.

For sampled point $j$, we consider three detached reference scores:
\begin{align}
d_j^{\mathrm{adv}}
&=
\operatorname{sg}
\left(
\max_{c\neq y_j}A_{j,c}-A_{j,y_j}
\right),
\label{eq:reference_adv_score}
\\
d_j^{\mathrm{conf}}
&=
-\operatorname{sg}(\bar{p}_{j,y_j}),
\label{eq:reference_conf_score}
\\
d_j^{\mathrm{margin}}
&=
\operatorname{sg}
\left(
\max_{c\neq y_j}\bar{p}_{j,c}
-
\bar{p}_{j,y_j}
\right).
\label{eq:reference_margin_score}
\end{align}
Confidence weighting favors references with higher ground-truth probability, whereas margin weighting favors those with a larger ground-truth--TopWrong probability margin. In the original implementation, the advantage-based score uses the maximum incorrect-class advantage, whose class need not coincide with the probability-based TopWrong.
For each rule $r$, we apply the same per-GPU sampled-batch normalization and clipping:
\begin{equation}
\widetilde{d}_j^{\,r}
=
\operatorname{clip}
\left(
\frac{d_j^r-\mu_r}{\sigma_r+\epsilon},
-d_{\max},d_{\max}
\right),
\label{eq:reference_score_normalization}
\end{equation}
where $\mu_r$ and $\sigma_r$ are the mean and population standard deviation of the sampled scores,
$\epsilon=10^{-8}$, and $d_{\max}=3$.

Let $\mathcal{S}$ denote the sampled point set and
$\mathcal{P}(i)=\{j\in\mathcal{S}:y_j=y_i,\ j\neq i\}$
the same-class reference set for anchor $i$. The positive-reference distribution is
\begin{equation}
q_{j\mid i}^{\,r}
=
\frac{
\exp(-\gamma\widetilde{d}_j^{\,r})
}{
\sum_{k\in\mathcal{P}(i)}
\exp(-\gamma\widetilde{d}_k^{\,r})
},
\qquad j\in\mathcal{P}(i),
\label{eq:reference_weighting_distribution}
\end{equation}
and zero otherwise, with $\gamma=1$.

Using normalized features $z_i=f_i/\|f_i\|_2$, all variants share the feature-induced distribution
\begin{equation}
p_\theta^f(j\mid i)
=
\frac{
\exp(z_i^\top z_j/\tau_f)
}{
\sum_{a\in\mathcal{S}\setminus\{i\}}
\exp(z_i^\top z_a/\tau_f)
},
\qquad \tau_f=0.1.
\label{eq:reference_feature_distribution}
\end{equation}
Its denominator includes all sampled non-self points, including different-class negatives.

The original anchor weighting is retained:
\begin{equation}
h_i
=
\operatorname{sg}
\left[
\operatorname{sigmoid}
\left(
\beta\widetilde{d}_i^{\,\mathrm{adv}}
\right)
\right],
\qquad \beta=1.
\label{eq:reference_anchor_weight}
\end{equation}
For valid anchors
$\mathcal{I}=\{i\in\mathcal{S}:|\mathcal{P}(i)|>0\}$,
the implemented feature objective is
\begin{equation}
\mathcal{L}_{\mathrm{feat}}^{\,r}
=
-\frac{
\sum_{i\in\mathcal{I}}h_i
\sum_{j\in\mathcal{P}(i)}
q_{j\mid i}^{\,r}\log p_\theta^f(j\mid i)
}{
\sum_{i\in\mathcal{I}}h_i
}.
\label{eq:reference_weighted_feature_loss}
\end{equation}

All variants preserve the sampling procedure, positive masks, self-exclusion, negative denominator, feature normalization, temperature, and loss coefficients. Training and evaluation follow the matched protocol in Section~\ref{sec:simpler_output_objective}. 
Table~\ref{tab:reference_weighting_comparison} shows that the original advantage-based weighting exceeds confidence- and margin-based weighting by 0.4\% and 0.6\%, respectively. These results support the advantage gap as a more effective signal for weighting same-class references under the same feature loss.

\begin{table}[t]
\centering
\caption{
Reference-weighting comparison on the ScanNet validation set.
CGRO and the feature-loss configuration are retained across variants.
}
\label{tab:reference_weighting_comparison}
\begin{tabular}{lc}
\toprule
Positive-reference weighting & mIoU (\%) \\
\midrule
Ground-truth confidence & 78.2 \\
Ground-truth--TopWrong probability margin & 78.0 \\
Original advantage-based weighting & \textbf{78.6} \\
\bottomrule
\end{tabular}
\end{table}

\subsection{Prediction Reliability Across RFKL Score Quantiles}
\label{app:rfkl_score_reliability}

RFKL assigns larger target weights to same-class reference points
with lower correction-demand scores. To examine the empirical basis
for this weighting rule, we analyze whether lower scores are associated
with more reliable predictions under a fixed baseline model. We use
cached baseline predictions across 312 ScanNetV2 validation scenes. Within each group, we rank points
by their reference scores and divide them into five quantile bins,
from Q1 (lowest scores) to Q5 (highest scores). For each bin, we
report class-balanced prediction accuracy, mean ground-truth
probability, and the mean signed probability margin
$p_{j,y_j} - p_{j,c_j^-}$, where $c_j^-$ denotes the highest-scoring
incorrect class for point $j$.

\begin{table}[t]
\centering
\caption{Prediction reliability across within-group RFKL score
quantiles on the ScanNetV2 validation set. Q1 and Q5 contain the
lowest- and highest-scoring points within each group, respectively.}
\label{tab:rfkl_score_reliability}
\begin{tabular}{lccc}
\toprule
Score quantile
& Class-balanced accuracy (\%) $\uparrow$
& GT probability $\uparrow$
& GT--TopWrong margin $\uparrow$ \\
\midrule
Q1 (lowest)  & 100.00   & 0.9701 & 0.9680 \\
Q2           & 100.00   & 0.9676 & 0.9647 \\
Q3           & $>99.99$ & 0.9624 & 0.9573 \\
Q4           & 97.04    & 0.9016 & 0.8588 \\
Q5 (highest) & 50.28    & 0.4516 & 0.0096 \\
\bottomrule
\end{tabular}
\end{table}

As shown in Table~\ref{tab:rfkl_score_reliability}, both the mean
ground-truth probability and the mean GT--TopWrong margin decrease
across successive score quantiles. Class-balanced accuracy exceeds
99.99\% in the three lowest-score bins, then drops to 97.04\% in Q4
and 50.28\% in Q5. The mean margin decreases from 0.9680 in Q1 to
0.0096 in Q5, indicating that the ground-truth class and its strongest
incorrect competitor receive nearly equal probabilities on average
in the highest-score bin. These results show that lower RFKL scores
are associated with higher prediction reliability under the baseline
model, supporting the use of lower-scoring points as higher-weight
same-class references.


\subsection{Retention of Corrected Predictions During Fine-Tuning}
\label{app:correction_retention}

To examine whether corrected predictions remain correct during
fine-tuning, we initialize CGRO, CGRO + UFKL, and PointCRO from
the same baseline checkpoint and track the same 2,999,421 points
that the baseline misclassifies on the ScanNetV2 validation set.
We evaluate each method every 10 epochs through epoch 80.
For each 20-epoch observation window, we compute the retention rate
as the fraction of points that are correctly classified at the start
of the window and remain correct at both subsequent checkpoints.
Although all methods start from the same set of baseline errors,
the points corrected at the start of a given window can differ
across methods. We also align the observation window to each
point's first observed correction. For points first observed to be
correct by epoch 60, we measure the fraction that remain correct
at both checkpoints 10 and 20 epochs later.

\begin{table}[t]
\centering
\caption{Retention of corrected predictions on the ScanNetV2
validation set. Retention is measured at checkpoints spaced
10 epochs apart. The highest rate in each row is shown in bold.}
\label{tab:correction_retention}
\begin{tabular}{lccc}
\toprule
Observation window & CGRO (\%) & CGRO + UFKL (\%) & PointCRO (\%) \\
\midrule
Epochs 10--30 & 51.81 & \textbf{52.62} & 46.60 \\
Epochs 20--40 & \textbf{55.75} & 55.21 & 48.48 \\
Epochs 40--60 & 60.11 & 61.07 & \textbf{61.83} \\
Epochs 60--80 & 71.77 & 70.01 & \textbf{76.09} \\
20 epochs after first observed correction
              & 47.16 & 49.04 & \textbf{50.03} \\
\bottomrule
\end{tabular}
\end{table}

As shown in Table~\ref{tab:correction_retention}, PointCRO has
lower retention than both comparison methods in the two early
windows and the highest retention in both later windows. The
largest advantage occurs at epochs 60--80, where PointCRO retains
76.09\% of the predictions corrected by the start of the window,
4.32 percentage points above the stronger comparison method.
When the window is aligned to each point's first observed
correction, PointCRO achieves 50.03\% retention, slightly above
CGRO + UFKL (49.04\%) and CGRO (47.16\%). The higher retention
of PointCRO is therefore most evident at the observed checkpoints
in the later stages of fine-tuning.

\subsection{Visualization Results on Multiple Datasets}

\begin{figure}[t]
  \begin{center}
    \centerline{\includegraphics[width=\linewidth]{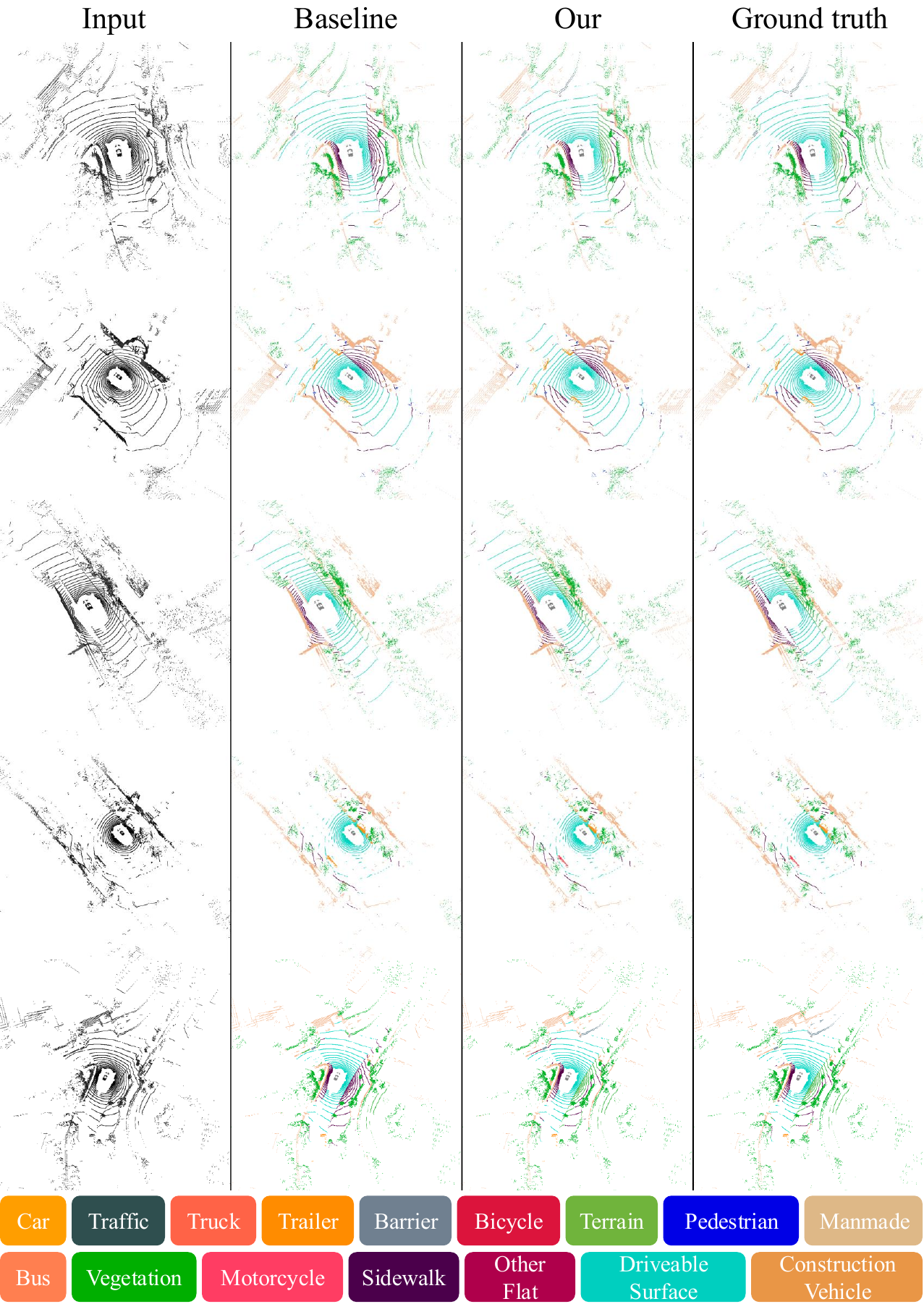}}
    \caption{
        Qualitative comparison of segmentation results on the nuScenes dataset, showing input point clouds, ground truth, the baseline, and predicted results from baseline + PointCRO.
        }
    \label{fig:nuscenes_1}
  \end{center}
\end{figure}

\begin{figure}[t]
  \begin{center}
    \centerline{\includegraphics[width=\linewidth]{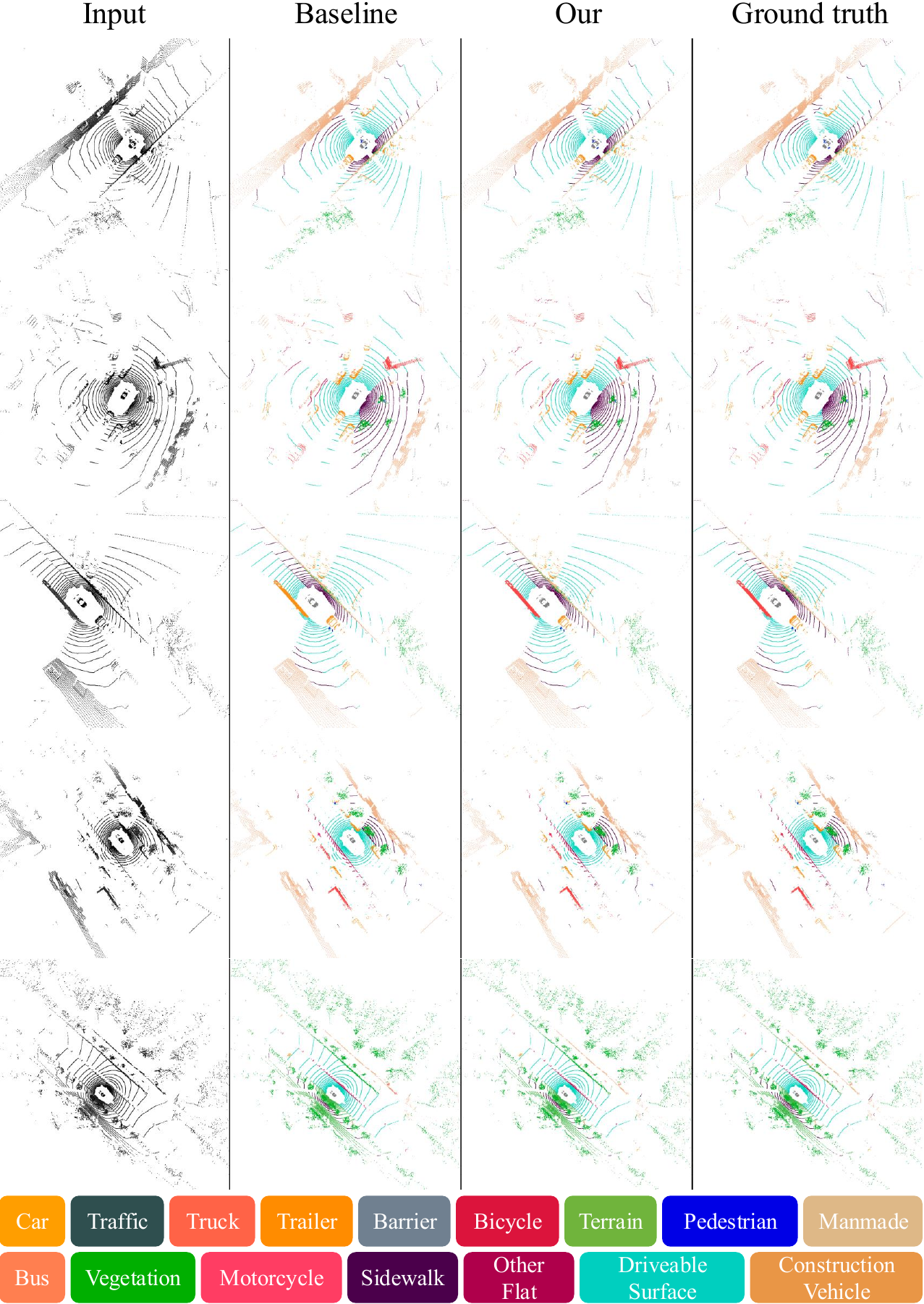}}
    \caption{
        Qualitative comparison of segmentation results on the nuScenes dataset, showing input point clouds, ground truth, the baseline, and predicted results from baseline + PointCRO.
        }
    \label{fig:nuscenes_2}
  \end{center}
\end{figure}

\begin{figure}[t]
  \begin{center}
    \centerline{\includegraphics[width=\linewidth]{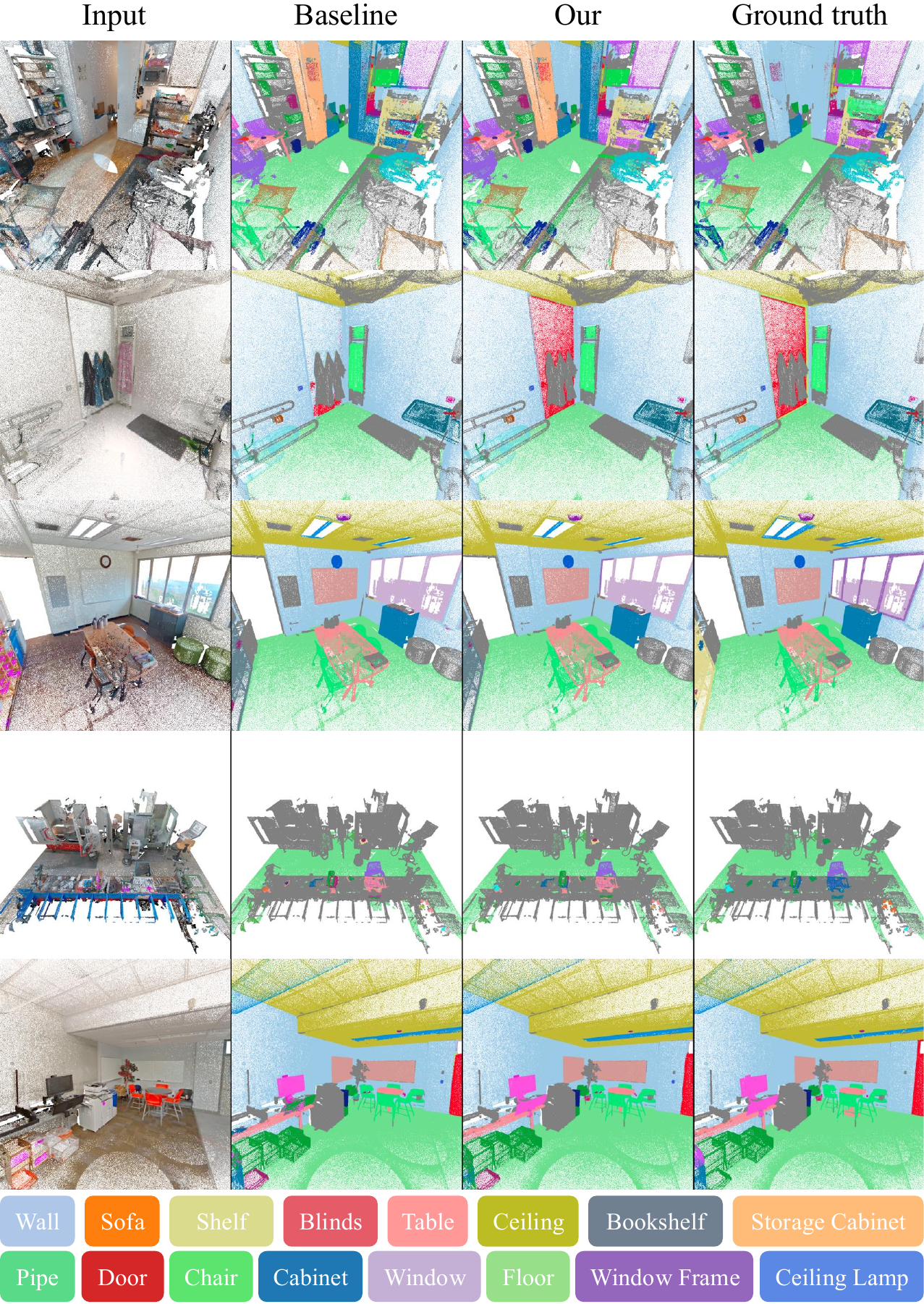}}
    \caption{
        Qualitative comparison of segmentation results on the ScanNet++ dataset.
        Our method effectively preserves fine-grained boundary details and semantic consistency, significantly outperforming the baseline in challenging scenarios.
        }
    \label{fig:scannetpp_1}
  \end{center}
\end{figure}

\begin{figure}[ht]
  \begin{center}
    \centerline{\includegraphics[width=\linewidth]{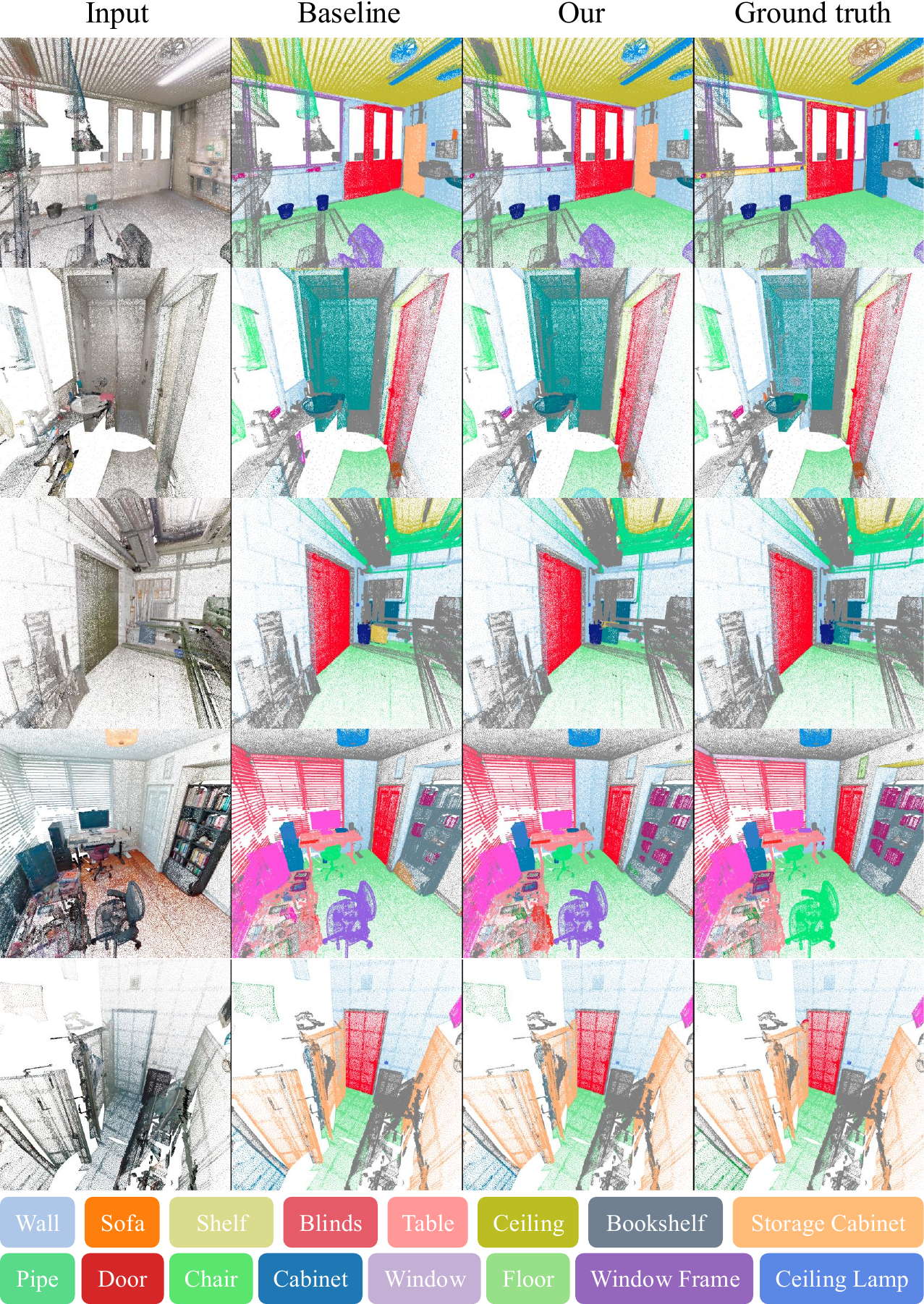}}
    \caption{
        Qualitative comparison of segmentation results on the ScanNet++ dataset.
        Our method effectively preserves fine-grained boundary details and semantic consistency, significantly outperforming the baseline in challenging scenarios.
        }
    \label{fig:scannetpp_2}
  \end{center}
\end{figure}

\begin{figure}[ht]
  \begin{center}
    \centerline{\includegraphics[width=\linewidth]{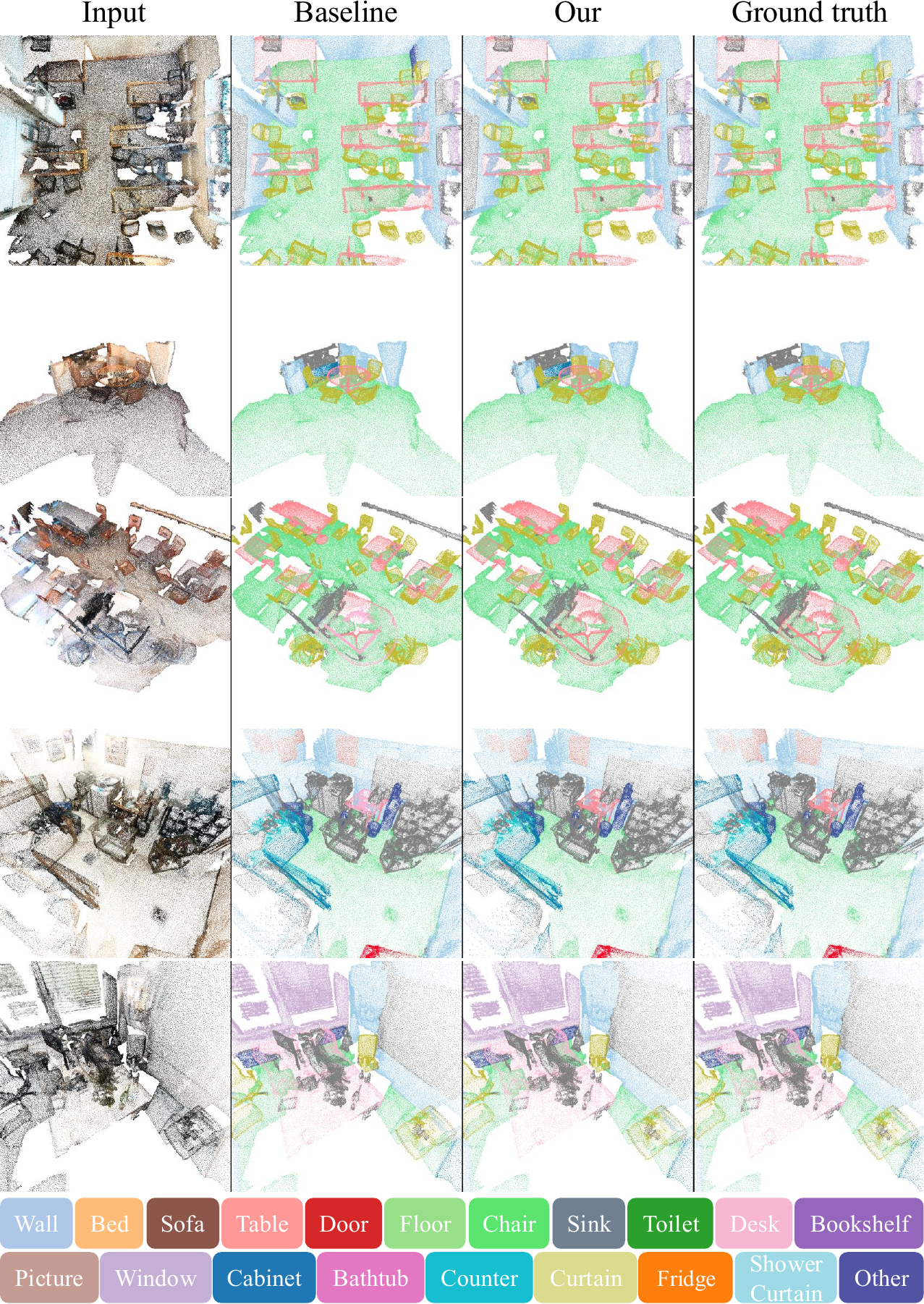}}
    \caption{
        Qualitative segmentation results on ScanNetV2. Compared with the baseline, Our method yields more accurate predictions in challenging regions, preserving finer boundary structures and improving semantic consistency.
        }
    \label{fig:scannet_1}
  \end{center}
\end{figure}

\begin{figure}[ht]
  \begin{center}
    \centerline{\includegraphics[width=\linewidth]{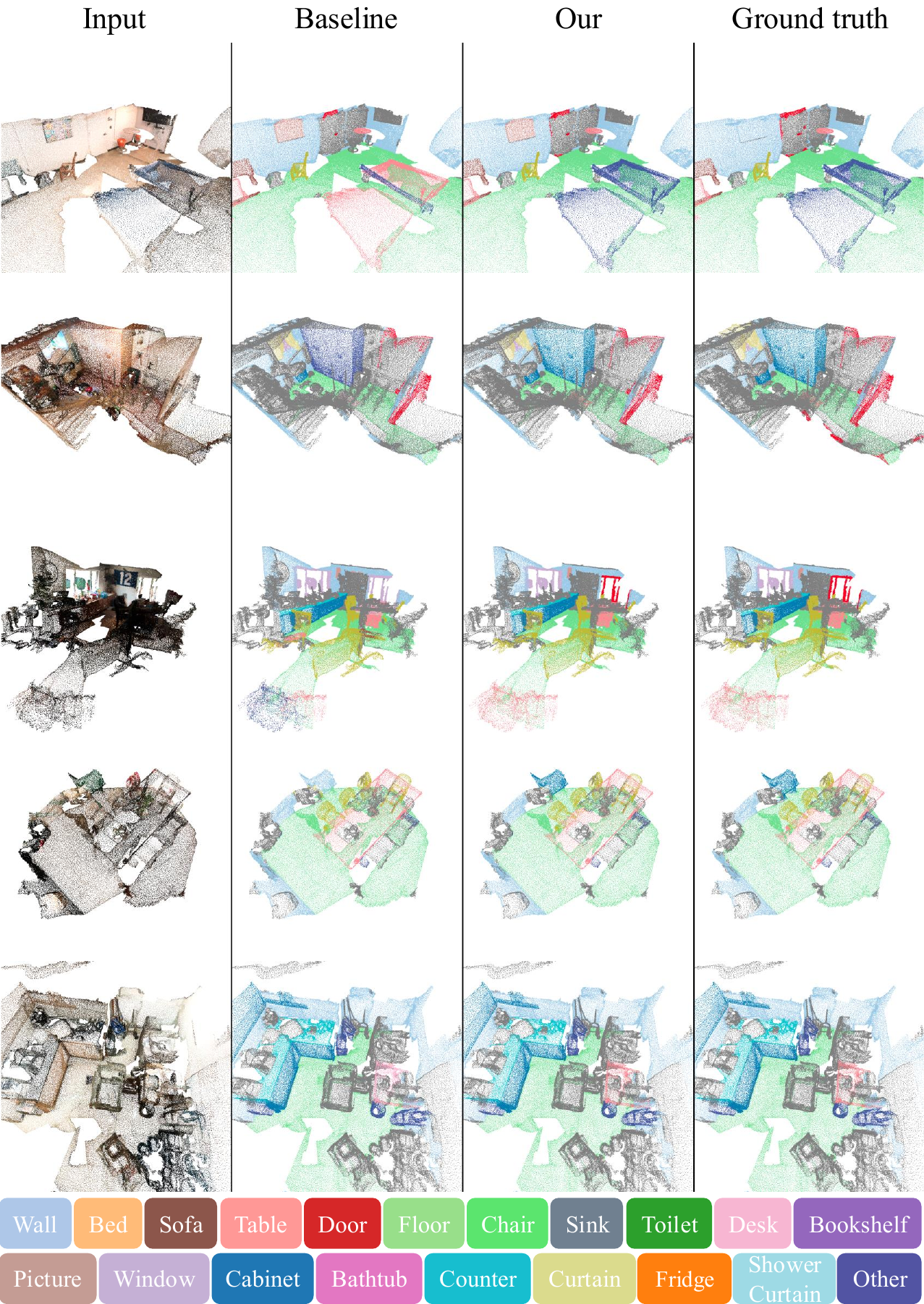}}
    \caption{
        Qualitative segmentation results on ScanNetV2. Compared with the baseline, Our method yields more accurate predictions in challenging regions, preserving finer boundary structures and improving semantic consistency.
        }
    \label{fig:scannet_2}
  \end{center}
\end{figure}

Qualitative visualizations of the nuScenes, ScanNet++, and ScanNetV2 datasets are provided in Figures~\ref{fig:nuscenes_1}--\ref{fig:scannet_2}, with point colors indicating their corresponding semantic labels.

\end{document}